\documentclass{article}

 \usepackage[main, final]{neurips_2026}
\usepackage[utf8]{inputenc} % allow utf-8 input
\usepackage[T1]{fontenc}    % use 8-bit T1 fonts
\usepackage{hyperref}       % hyperlinks
\usepackage{url}            % simple URL typesetting
\usepackage{booktabs}       % professional-quality tables
\usepackage{amsfonts}       % blackboard math symbols
\usepackage{nicefrac}       % compact symbols for 1/2, etc.
\usepackage{microtype}      % microtypography
\usepackage{listings}
\usepackage{xcolor}         % colors
\usepackage{booktabs}
\usepackage{multirow}
\usepackage{longtable}
\usepackage{wrapfig}
\usepackage[table]{xcolor}
\usepackage{graphicx}
\usepackage{hyperref}
\usepackage{fontawesome5}

\usepackage{amssymb}
\usepackage{amsmath}
\usepackage{algorithm}
\usepackage{algorithmic}

\usepackage[capitalize,noabbrev]{cleveref}

\newtheorem{theorem}{Proposition}

\newcommand{\method}{MSA-Evolver}
\newcommand{\methods}{MSA-Evolver }

\title{Search, Edit, and Fold: LLM-Guided MSA Optimization for Protein Conformation Prediction}

\author{
    Yu Pei$^{12}$
    \quad Jiangtao Feng$^{1}$ \quad Hao Wang$^{12}$ \quad Dongyu Xue$^{1}$ \quad Keyue Qiu$^{12}$ \\
    \textbf{Hao Zhou$^{12}$\thanks{Correspondence to Hao Zhou (zhouhao@air.tsinghua.edu.cn).}  \quad Wei-Ying Ma$^{12}$}\\
$^1$ Institute of AI Industry Research (AIR), Tsinghua University\\
$^2$ Department of Computer Science and Technology, Tsinghua University\\
\texttt{yupei.wp@gmail.com} \\
\texttt{\{zhouhao,maweiying\}@air.tsinghua.edu.cn} \\
}

\begin{document}

\maketitle

\begin{abstract}

% Multiple sequence alignments (MSAs) provide the evolutionary context that enables modern protein structure prediction models. However, the massive size of MSA space often introduces redundancy and noise, making it difficult for models to extract signals associated with rare alternative conformations. We propose \textbf{\method}, a framework that treats MSA manipulation as a programmable editing task performed by a language model. Instead of relying on predefined filtering or random subsampling rules, \method allows the language model to automatically modify MSAs and generate informative subsets tailored for structure prediction. To efficiently explore the vast MSA editing space, we integrate recursive task decomposition and environment feedback within a tree-based search strategy. Evaluations across several multi-conformation protein datasets show that \method improves the accuracy of alternative conformation prediction compared with existing MSA sampling and clustering approaches.

Accurately identifying alternative protein conformations remains a fundamental challenge, particularly when functionally relevant states are encoded by sparse evolutionary signals within large multiple sequence alignments (MSAs). 
In this work, we reformulate protein conformation prediction as a combinatorial search problem in MSA space, shifting the focus from structure divergence to evolutionary information discovery. 
We introduce \textbf{\method}, an optimization framework that 
enables LLM with direct manipulation and iterative exploration of MSAs. Specifically, \methods introduces a unified action space for MSA editing together with a feedback-guided multi-step reasoning strategy that allows the language model to progressively explore, evaluate, and refine candidate MSAs based on historical search trajectories.
Our framework efficiently identifies informative sub-MSAs under limited folding budgets and substantially improves the prediction accuracy of alternative conformations, including open-closed, inward-outward, apo-holo, fold-switching, and intrinsically disordered proteins.

\end{abstract}

\section{Introduction}
\label{intro}

\begin{figure*}[t]
\centering

\includegraphics[width=0.99\textwidth,page=1]{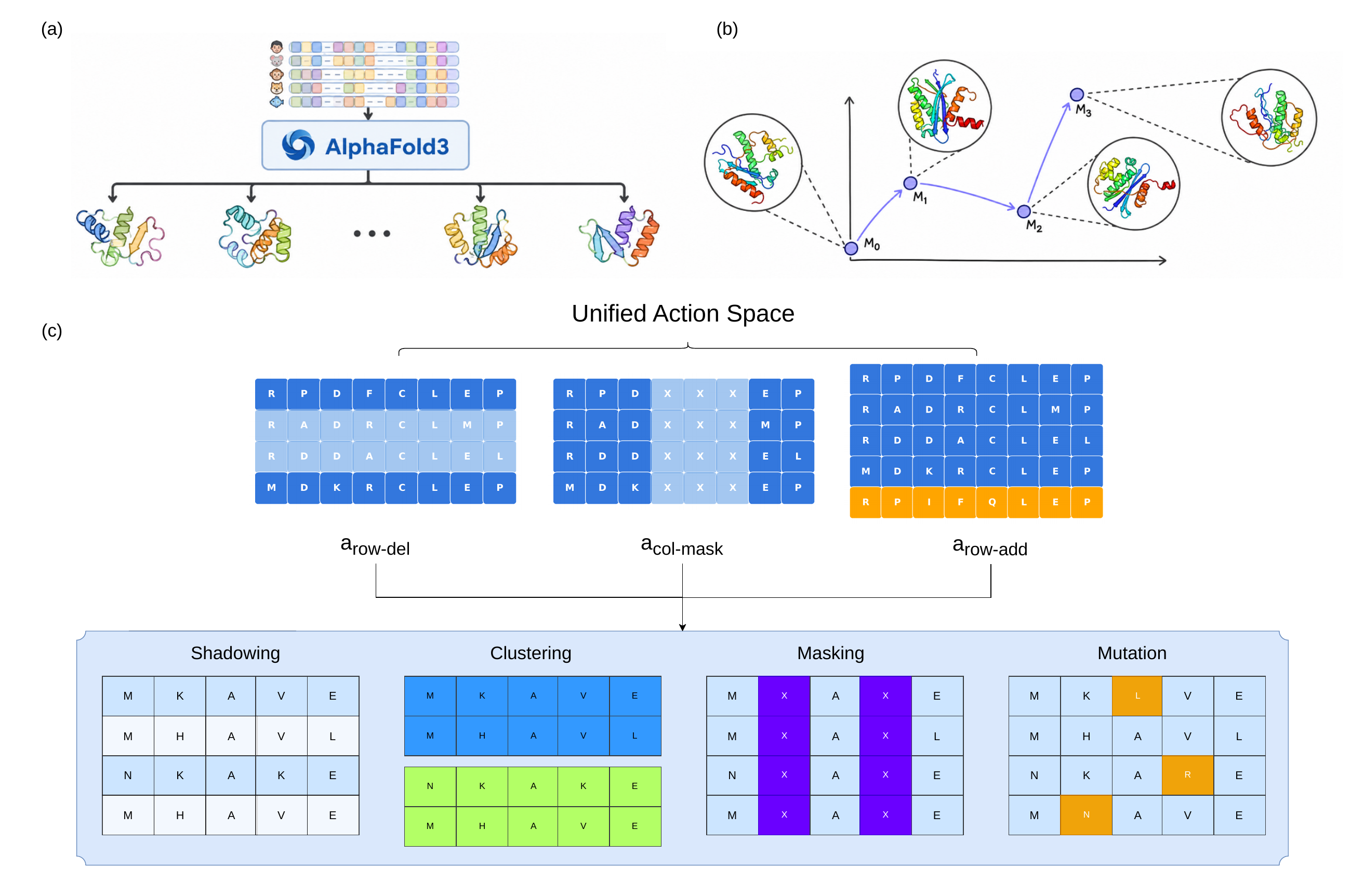}

\vspace{3pt}

\includegraphics[width=0.99\textwidth,page=2]{figs/method_fig_new_v2_upper.pdf}

\caption{
\textbf{(a)} Protein conformation prediction has been considered a task of structure ensemble.
\textbf{(b)} We reformulate protein conformation prediction as a combinatorial searching problem in MSA Space.
\textbf{(c)} Unified action space is construct for LLM to systematically operate MSA.
\textbf{(d)} A framework of LLM-driven multi-step reasoning and iterative search.
\textbf{(e)} Searching strategy in MSA Space balancing exploration and efficiency.
}
\label{fig:method}
\end{figure*}

% \yupei{From Application: Conformation Prediction -> searching MSA Space}

% \yupei{From LLM: Long-context + multi-step reasoning}

Proteins perform their biological functions including transcription \citep{tan1990dna, roberts1994activator}, metabolism \citep{li1999fatty, rathmell2003akt} and intracellular communication \citep{schneider2013exosomes} by transitioning between multiple conformational states. Thus, identification of these alternative conformations is essential for understanding and discovery of a biological mechanism. Despite the success of AlphaFold \citep{jumper2021highly, abramson2024accurate} series in modeling static structures and protein interactions, they often underperform in identifying remote alternative conformations compared to computationally intensive molecular dynamics (MD) simulations. This limitation is closely related to their dependence on multiple sequence alignments (MSAs), which serve as the primary source of evolutionary constraints for structure inference \citep{lazou2024predicting}.

The challenges of utilizing MSA information in protein conformation prediction lie in the imbalance of MSA quantity and quality at evolutionary level. Modern retrieval pipelines such as MMseqs2 \citep{steinegger2017mmseqs2} and ColabFold \citep{mirdita2022colabfold} produce increasingly large MSAs, however, evolutionary homology signals that encode conformational switching are typically sparse and subtle. This imbalance suggests that the key challenge is not merely generating diverse structures, but also identifying and isolating informative sub-MSAs that preserve these functionally critical signals.

% To extract specialized sub-MSAs, previous methods typically rely on biologically inspired and manually designed MSA manipulation operations, such as shadowing \citep{del2021sampling}, filtering \citep{zhang2026assessment}, masking \citep{kalakoti2025afsample2, kalakoti2026afsample3}, clustering \citep{lazou2024predicting}, and introducing sequence mutations \citep{stein2022speach_af}. Although these approaches have demonstrated that modification of MSA strongly influences conformational outcomes, their effectiveness often depends on intuitively designed algorithms based on protein-specific empirical observations. 

To extract specialized sub-MSAs, previous studies typically rely on biologically inspired and manually designed MSA manipulation strategies, such as shadowing \citep{del2021sampling}, filtering \citep{zhang2026assessment}, masking \citep{kalakoti2025afsample2, kalakoti2026afsample3}, clustering \citep{lazou2024predicting}, and introducing sequence mutations \citep{stein2022speach_af}. These approaches demonstrate that modification of MSA can substantially influence the conformational preferences of folding models. 
% However, existing methods are largely constructed from biological intuition and protein-specific empirical observations.
% , where operations are often tailored to particular conformational transitions or protein families. Consequently, their applicability remains narrow and difficult to generalize across diverse proteins and dynamic behaviors. 
However, these pipelines are predominantly rule-based and heavily rely on biological expert intervention to design and select MSA operations, limiting their scalability and automation.

Motivated by these limitations, we reformulate protein conformation prediction as a combinatorial search problem in MSA space, where each state corresponds to a modified MSA and each transition represents a unified operation over sequences or residues. From this perspective, the objective is no longer to manually engineer specialized MSA heuristics but to automatically discover informative combinations of MSA editing operations that can effectively modulate folding behavior. This reformulation naturally motivates the introduction of large language models (LLMs). Recent advances have shown that LLMs possess strong capabilities in structured reasoning \citep{patil2025advancing}, iterative decision-making \citep{cheng2025empowering}, and navigating complex search spaces \citep{xiong2024search, xi2025survey}. More importantly, LLMs provide a more meta-level paradigm for protein conformation prediction: instead of directly designing folding algorithms and models, LLMs could act as intelligent controllers that adaptively optimize the inputs of powerful folding models through iterative MSA exploration.

% Motivated by these limitations, we reformulate the task of manually-designed MSA decoration as combinatorial search problem in MSA space, where each state corresponds to a modified MSA and each transition represents a unified and standard operation over sequences or residues. Under this formulation, the central challenge shifts to automatically discovering informative combinations of MSA operations which naturally motivates the introduction of large language models (LLMs). Recent advances have shown that LLMs possess strong capabilities in structured reasoning \citep{patil2025advancing}, iterative decision-making \citep{cheng2025empowering}, and navigating complex search spaces \citep{xiong2024search, xi2025survey}, making them promising choice for adaptive MSA exploration. 

However, directly applying LLMs to MSA manipulation remains challenging. First, MSAs can be extremely large, exceeding the effective context length of LLMs \citep{liu2025comprehensive, bai2025longbench}. Second, general-purpose LLMs are not trained to model protein evolutionary landscapes or sequence--structure coupling, thus lack the ability to retrieve homolog combinations or estimate the structural effects of MSA operations \citep{10.1093/nargab/lqae150, chen2024endowing}.

To address the obstacles above, we propose \textbf{\method, an LLM-driven search framework for MSA optimization}. As shown in Figure \ref{fig:method}, instead of passively encoding the entire MSA, we introduce a unified action space for MSA manipulation, which defines the transition operators of the MSA search process. To enable scalable exploration, we introduce a feedback-oriented multi-step reasoning mechanism, enabling the LLM to iteratively explore, evaluate, and refine candidate MSAs through a structured search process with branching and backtracking. Empirically, our method consistently improves the prediction of diverse conformational transitions, including \textbf{open-closed, inward-outward, apo-holo, fold-switching and intrinsically disordered proteins} with limited folding budget. The contributions of this work are summarized as follows:

\label{intro:contribution}
\begin{itemize}
    \item We reformulate protein conformation prediction as a combinatorial search problem in MSA space, shifting the focus from structure generation to evolutionary signal retrieval.
    \item We propose a unified MSA action space with minimal yet expressive operations, enabling flexible and systematic exploration of the MSA space.
    \item We develop a feedback-driven multi-step reasoning framework that allows LLMs to perform iterative search with evaluation and refinement at test time.
    % add experiment advantage
\end{itemize}

\section{\method}
\label{sec:method}
Aiming to explore the high-dimensional MSA space for alternative protein conformations, \methods empowers an LLM to reason over historical search trajectories and iteratively propose MSA modifications, thereby enabling selective conformational exploration. 
We first formulate conformation discovery as an MSA exploration problem, defining the search objective and state space over which the LLM operates. 
Next, we construct a unified MSA editing action space, including row shadowing, row addition, and column masking, which enables the LLM to perform structured state transitions through diverse evolutionary perturbations. 
Finally, we model the entire procedure as a multi-step decision-making process, allowing the LLM to leverage trajectory-level context for progressive and context-aware exploration in the MSA space.

\subsection{Problem Setup: Conformation Searching}
% Refer to POMDP process
Formulating MSA manipulation as a combinatorial search problem rather than structure ensembling, our aim is to find remote conformations in finite attempts. Let a multiple sequence alignment (MSA) be represented as a matrix:
\begin{equation}
M \in \Sigma^{N \times L} \quad \Sigma = \{\mathrm{AA}\} \cup \{-,X\}
\end{equation}

where $\mathrm{AA}$ stands for 20 amino acid, $-$ stands for gap, $X$ means uncertain residue which is also masked residue, $N$ is depth of searched MSA, $L$ means protein sequence length.

Therefore, the MSA search space is defined as
$\mathcal{M}
=
\bigcup_{N=1}^{\infty}
\Sigma^{N \times L}
$
Given an initial MSA \(M_0\), our goal is to search within the MSA space \(\mathcal{M}\) to identify alternative MSAs that induce different structural conformations:
\begin{equation}
M^* =
\arg\max_{M \in \mathcal{M}}
V(M)
\end{equation}

\(V(M)\) is an evaluation function that measures the structural difference induced by MSA \(M\), which will be integrated later into a partially observable Markov decision process(POMDP) process. $M^*$ means the potential optimal point.

\begin{table}[t]
\centering
\setlength{\tabcolsep}{8pt}
\renewcommand{\arraystretch}{1.3}
\caption{Unified formulation of MSA editing operations.}
\label{tab:action_space}
\resizebox{\textwidth}{!}{
\begin{tabular}{c | c | c | c}
\toprule
\textbf{MSA Actions} & \textbf{Row Shadowing} & \textbf{Row Addition} & \textbf{Column Masking} \\

\midrule

\midrule

\textbf{\textit{Symbol }}
& $a_{row-del}$ 
& $a_{row-add}$  
& $a_{col-mask}$  \\

\midrule

\midrule

\textbf{\textit{Transformation }}
& $M' = M[\mathcal{I}, :]$ 
& $M' = \begin{bmatrix} M \\ \widetilde{M} \end{bmatrix}$ 
& $M'_{i,j} =
\begin{cases}
X, & j \in \mathcal{J} \\
M_{i,j}, & \text{otherwise}
\end{cases}$ \\

\midrule

\midrule

\textbf{\textit{Shape} }
& $\Sigma^{N \times L} \rightarrow \Sigma^{N' \times L}$ 
& $\Sigma^{N \times L} \rightarrow \Sigma^{(N+\Delta N) \times L}$ 
& $\Sigma^{N \times L} \rightarrow \Sigma^{N \times L}$ \\

\midrule

\midrule

\textbf{\textit{Deterministic}} 
& $\mathcal{I} \subset \{1,\dots,N\}$ 
& $\widetilde{M} \sim p_{\text{PLM}}(\cdot \mid M)$ 
& $\mathcal{J} \subset \{1,\dots,L\}$ \\

% \textbf{Description} 
% & Select informative subset of sequences (denoising / sparsification) 
% & Augment MSA with generated sequences to shift distribution 
% & Mask residue positions to perturb structural constraints \\

\bottomrule
\end{tabular}
}
\end{table}

\subsection{Action Space Construction}
\label{method:action_space}

To solve the combinatorial puzzle in the MSA space, we construct a unified action space together with a policy-driven generation mechanism. Given the current state $s = M$, the language model acts as a stochastic policy that proposes candidate actions conditioned not only on the current MSA $M$ but also on historical information $\mathcal{H}$:
\begin{equation}
a^{(i)} \sim p_\theta(a \mid M, \mathcal{H}), \quad i = 1, \dots, k
\end{equation}
where $\mathcal{H}$ denotes the accumulated context, including explored actions and their evaluation scores. Each action $a$ induces a transition in the MSA space $M' = T(M, a)$ where $T(\cdot)$ is a transition operator defined over MSA matrices. Therefore, the thought generator $G$ can be formulated as a policy-guided proposal operator:
\begin{equation}
G(p_\theta, M, k, \mathcal{H}) = \{ T(M, a^{(i)}) \}_{i=1}^k
\end{equation}
Where $k$ nodes are expanded from the current state $M$. As shown in Table \ref{tab:action_space}, we support 3 types of actions as basis, expecting to cover the MSA space with their compositions:
\begin{equation}
\label{eq:compose}
a = a_{\text{col-mask}} \circ a_{\text{row-add}} \circ a_{\text{row-del}}
\end{equation}

\paragraph{(1) Row Shadowing $\quad a_{row-del} \quad$:}

Row shadowing action operates MSA by selecting a subset of informative rows. Covering MSA clustering as a particular case, this operation can be interpreted as finding specific evolutionary couplings and removing low-quality homologous sequences, thereby sharpening the signal of evolutionary constraints. By dynamically controlling sequence diversity and depth, row shadowing allows the search process to focus on more relevant evolutionary patterns and prevents the model from being dominated by noisy or biased alignments.

\paragraph{(2) Row Addition $\quad a_{row-add} \quad$:}
Row addition action operates MSA by replenishing evolutionary information inside protein language models. Conditioned on the existing alignment, this operation expands the original MSA space by introducing new sequences beyond the observed data. This causes direct distributional shifts, thus being effective when exploring underrepresented or missing regions of the MSA landscape.

\paragraph{(3) Column Masking and Re-Masking $\quad a_{col-mask} \quad$:}

Column masking and re-masking action operate MSA by breaking existing co-evolutionary relations between residues. Replacing selected positions with an unknown token $X$, this operation weakens specific positional constraints, forcing the structure prediction model to reconsider structural dependencies under partial information, thus enclose more possibilities and potential for alternative conformations.

\paragraph{Coverage of Action Space}
Iterative search is conducted each step appling a composed action $a_i$, the reachable MSA space induced by \(G\) after \(t\) steps is:
\begin{equation}
\mathcal{M}^{\text{comp}}_t(M_0) = \{ M_t \mid M_t = T(\cdot, a_t) \circ \dots \circ T(M_0, a_1), \ a_i \sim p_\theta(\cdot \mid M_{i-1}) \}
\end{equation}
Compared with prior methods that rely on a single type of MSA manipulation, the proposed compositional action space subsumes a significantly broader set of reachable MSA states.

\begin{theorem} The composed action space subsumes any single-action reachable space:
\begin{equation}
\forall \text{ single action type } \alpha, \quad 
\mathcal{M}^{\alpha}_t(M_0) \subseteq \mathcal{M}^{\text{comp}}_t(M_0)
\end{equation}

\label{proposition:action_space}
\end{theorem}

where $\mathcal{M}^{\text{single}}_t(M_0)$ denote the reachable space under a single type of operation, including row shadowing , row clustering, column masking, and single residue mutations. Proofs and explanations found in Appendix \ref{app:proof}. Importantly, this unified formulation not only enlarges the searchable MSA space but also provides a structured interface for the LLM to perform iterative reasoning and trajectory-level planning, which forms the foundation of the multi-step exploration framework introduced next.

\subsection{Multi-step Context Exploration}
With the unified MSA action space defined above, MSA optimization naturally becomes a sequential decision-making problem where we allow the model to iteratively compose actions, forming a trajectory of edits over the MSA. This formulation enables structured exploration of the exponentially large MSA space and provides a principled way to balance exploration and exploitation through multi-step reasoning.

\paragraph{Conformation Search as a POMDP}
A key challenge through MSA exploration is that the quality of an MSA is not directly observable. The usefulness of an edited MSA can only be assessed indirectly through the structures predicted by a folding model. To capture this partial observability, we formulate MSA optimization for protein conformation prediction as a POMDP $\langle \mathcal{S}, \mathcal{A}, \mathcal{O}, T, \Omega = p_F, R, \gamma \approx 0 , b_0=\{M_0\} \rangle$.

where:
\begin{itemize}
    \item \textbf{State} $\mathcal{S}$: MSA states $s_t = M_t$, with initial state $s_0 = M_0$.
    \item \textbf{Action} $\mathcal{A}$: Composed MSA editing operations defined in Section~\ref{method:action_space}.
    \item \textbf{Observation} $\quad \mathcal{O}$: Predicted structures $y_{t+1} \sim p_F(\cdot \mid s_{t+1})$ from the folding model.
    \item \textbf{Transition Function} $T$: $s_{t+1} = T(s_t, a_t)$.
    \item \textbf{Reward} $R$: $R(s_t) = \frac{1}{|\mathcal{B}_t|} \sum_{y' \in \mathcal{B}_t} \mathrm{RMSD}(y_t, y')$
    \item \textbf{Belief} $b_t$: A set of anchor structures $\mathcal{B}_t$.
\end{itemize}

Under this formulation, the LLM acts as a policy:
\begin{equation}
\pi = p_\theta(a_t \mid s_t, \mathcal{H}_t), \quad 
\mathcal{H}_t = \mathcal{H}_{t-1} \cup \{(a_t, R(s_t))\}
\end{equation}
where $\mathcal{H}_t$ aggregates historical actions and their outcomes, enabling context-aware decision making, and proxy reward metric $R(s_t)$ encourages structural diversity and promotes exploration of alternative conformations. At each step, the language model must balance proposing diverse MSA edits to discover unseen conformations and refining promising MSA regions that already yield high-quality structures. The diversity-based reward and historical context together guide this trade-off, encouraging the model to avoid premature convergence while still focusing on high-potential regions of the search space.

\paragraph{Multi-step Reasoning through POMDP}
The formulation above allows the LLM to perform multi-step reasoning by explicitly conditioning on past actions and rewards. To approximate the latent state of the POMDP, we maintain a belief state represented by a set of structurally diverse anchors $b_t = \mathcal{B}_t$. A newly predicted structure is added to the belief set if it is sufficiently different:
\begin{equation}
y_t \in \mathcal{B}_t 
\quad \text{if} \quad 
\min_{y' \in \mathcal{B}_{t-1}} \mathrm{RMSD}(y_t, y') > \delta
\end{equation}

This mechanism explicitly tracks explored conformational modes and provides a memory of the search process. To further stabilize exploration, we maintain a beam of candidate MSA states:
\begin{equation}
S_t = \mathrm{Top}_k \left( \bigcup_{s \in S_{t-1}} G(p_\theta, s, k, \mathcal{H}_{t-1}) \right)
\end{equation}

This allows parallel exploration of multiple trajectories while retaining the most promising candidates. The optimal state is then selected as:
\begin{equation}
s_t^* = \arg\max_{s \in S_t} R(s)
\end{equation}

Overall, by combining a unified action space, belief-guided exploration, and LLM-driven policy reasoning, \method~enables efficient navigation of the MSA space and achieves a principled balance between exploration and exploitation.

\begin{table*}[t]
\centering
\caption{Mean best-matching TM-score between predicted structures and target conformations across four types of conformationally changing proteins. Scores are reported with respect to the preferred and alternative conformations. The best result in each column is shown in \textbf{bold}.}
\label{tab:results_main_4dataset_10samples}
\vspace{5pt}
\resizebox{\textwidth}{!}{
\begin{tabular}{lcccccccc}
\toprule
\textbf{Method}
& \multicolumn{2}{c}{\textbf{Open--Close}}
& \multicolumn{2}{c}{\textbf{In--Out}}
& \multicolumn{2}{c}{\textbf{Apo--Holo}}
& \multicolumn{2}{c}{\textbf{Fold--Switch}} \\
& \textbf{Pref.} & \textbf{Alter.}
& \textbf{Pref.} & \textbf{Alter.}
& \textbf{Pref.} & \textbf{Alter.}
& \textbf{Pref.} & \textbf{Alter.} \\
\midrule

AlphaFold2
& 0.911 & 0.806
& 0.827 & 0.544
& 0.868 & 0.757
& 0.774 & 0.636 \\

AlphaFold3
& 0.926 & 0.800
& 0.828 & 0.532
& 0.865 & 0.751
& 0.780 & 0.620 \\

\midrule
\multicolumn{9}{c}{\textit{Structure-based}} \\
\midrule

ESM-Diff
& 0.874 & 0.793
& 0.796 & 0.544
& 0.856 & 0.755
& 0.690 & 0.569 \\

ProtTeX
& 0.469 & 0.437
& 0.458 & 0.390
& 0.781 & 0.692
& 0.610 & 0.490 \\

AlphaFlow
& 0.914 & 0.811
& 0.828 & 0.580
& 0.874 & 0.776
& 0.780 & 0.636 \\

\midrule
\multicolumn{9}{c}{\textit{MSA-based}} \\
\midrule

AF-Cluster
& 0.869 & 0.807
& 0.724 & 0.588
& 0.854 & 0.772
& 0.717 & 0.601 \\

MSA-Subs.
& 0.920 & 0.843
& 0.839 & 0.642
& 0.881 & 0.783
& 0.784 & 0.643 \\

AFSample2
& 0.933 & 0.847
& \textbf{0.862} & \textbf{0.697}
& 0.880 & 0.778
& 0.792 & 0.641 \\

AFSample3
& 0.922 & 0.850
& 0.829 & 0.668
& 0.879 & 0.784
& 0.771 & 0.630 \\

\cellcolor{gray!12}\textbf{MSA-Evolver}
& \cellcolor{gray!12}\textbf{0.940} & \cellcolor{gray!12}\textbf{0.854}
& \cellcolor{gray!12}0.861 & \cellcolor{gray!12}0.665
& \cellcolor{gray!12}\textbf{0.888} & \cellcolor{gray!12}\textbf{0.797}
& \cellcolor{gray!12}\textbf{0.852} & \cellcolor{gray!12}\textbf{0.683} \\

\bottomrule
\end{tabular}
}
\end{table*}

\begin{wraptable}{r}{0.65\textwidth}
\centering

\caption{Best matching RMSD compared to 5 kinetic BPTI conformations. The Conf.3 column is highlighted as the most challenging and key conformation. Best performing result is \textbf{bolded} and second-best value is \underline{underlined}.}
\vskip 0.1in
\label{table:bpti}
\resizebox{0.65\textwidth}{!}{
\begin{tabular}{c c c c c c | c}
\toprule
RMSD(\AA)$\downarrow$ & Conf.1 & Conf.2 & \cellcolor{blue!10}Conf.3 & Conf.4 & Conf.5 & Avg. \\
\midrule

\multicolumn{7}{c}{\textit{Structure-based}} \\

\midrule

ProtTeX  & 1.74 & 2.59 & \cellcolor{blue!10}2.33 & 1.97 & 1.93 & 2.11 \\
ESMDiff  & 0.90 & 1.58 & \cellcolor{blue!10}2.03 & \textbf{1.28} & 1.05 & 1.37 \\

\midrule

\multicolumn{7}{c}{\textit{MSA-based}} \\

\midrule

AF\_cluster & 0.92 & 1.46 & \cellcolor{blue!10}\underline{1.78} & \underline{1.35} & 0.96 & \underline{1.29} \\
MSA-Subs & 0.91 & 1.60 & \cellcolor{blue!10}2.16 & 1.57 & 0.97 & 1.44 \\
AFSample2 & \textbf{0.87} & 1.61 & \cellcolor{blue!10}2.15 & 1.48 & \textbf{0.91} & 1.40 \\
AFSample3 & 0.92 & 1.57 & \cellcolor{blue!10}2.16 & 1.62 & 0.97 & 1.45 \\

\cellcolor{gray!12} \textbf{\method} 
& \cellcolor{gray!12} \underline{0.89} 
& \cellcolor{gray!12} \textbf{1.31} 
& \cellcolor{blue!10}\textbf{1.76} 
& \cellcolor{gray!12} 1.54 
& \cellcolor{gray!12} \textbf{0.91} 
& \cellcolor{gray!12} \textbf{1.28} \\

\bottomrule
\end{tabular}
}
\end{wraptable}

\section{Experiments}
\label{sec:exp}

The effectiveness of \method~is widely confirmed across various types of proteins. In this section, we first introduce an integrated evaluation dataset and our main experimental result on conformation changing pairs. Then followed by conformation prediction of intrinsically disordered proteins(IDPs) and case study of multiple conformation protein: Bovine pancreatic trypsin inhibitor(BPTI). Ablation studies also demonstrate the contribution of \method's unified action space and exploration strategy. For more experimental details, please refer to Appendix \ref{app:exp}.

\subsection{Main Results: Prediction of Conformation Changing Pairs}

\paragraph{Evaluation Datasets}
To comprehensively evaluate the ability of \method~to predict diverse conformations beyond AlphaFold3 \citep{abramson2024accurate}, we construct a hybrid benchmark consisting of 227 proteins with experimentally verified conformational changes. These proteins cover four representative categories of biological processes: \textbf{(1) 45 Open/Closed} state protein pairs following \citep{kalakoti2025afsample2}, which is the union of dataset OC23 and OC23 $>$ 85. \textbf{(2) 16 Inward/Outward} transporter proteins \citep{kalakoti2025afsample2}, which mainly involve membrane transport processes accompanied by large-scale conformational rearrangements. \textbf{(3) 90 Apo/Holo} pairs with ligand-induced conformational changes following \citep{jing2023eigenfold}. (4) 76 Fold-Switching proteins following \citep{chakravarty2022alphafold2}, which are collected from PDB \citep{burley2017protein} but AlphaFold2 \citep{jumper2021highly} fails to capture both state.
% \yupei{More detailed introduce}
All protein structures listed above are associated with unique PDB identifiers. The detailed lists of protein targets are provided in Appendix \ref{app:datasets}.

\paragraph{Baselines}
To provide a comprehensive and fair comparison for evaluating the effectiveness of \method, we consider two categories of baseline methods.
\begin{itemize}
    \item \textbf{AlphaFold-series.}
    We include AlphaFold2~\citep{jumper2021highly} and AlphaFold3~\citep{abramson2024accurate, bytedance2025protenix} as structure-prediction baselines.

    \item \textbf{Structure-based methods.} Parameterized generative models have recently demonstrated strong capabilities in exploring the structural sample space of proteins. \textbf{AlphaFlow}~\citep{jing2024alphafold} applies flow matching to generate diverse protein conformations. \textbf{ProtTeX} \citep{ma2025prottex} is a hybrid language model designed to model the joint sequence--structure--function space of proteins, trained on additional self-constructed datasets. \textbf{ESM-Diff} \citep{lu2024structure} integrates the evolutionary information captured by masked language models with a structure decoder based on masked diffusion.  
    \item \textbf{MSA-based methods.} These approaches build upon the inference pipeline of AlphaFold3 \citep{abramson2024accurate} and focus on manipulating retrieved MSAs, whose variations can significantly influence the resulting structural conformations. We include \textbf{AF-cluster} \citep{wayment2024predicting}, a representative method that discovers diverse conformations through clustering analysis of MSA representations; \textbf{MSA-Subsampling} (MSA-Subs.), an approach that identifies alternative conformations by shadowing MSAs; and \textbf{AFSample2} \citep{kalakoti2025afsample2} and \textbf{AFSample3} \citep{kalakoti2026afsample3}, a series of methods that encourage conformational diversity by masking MSA columns to disrupt original co-evolutionary signals.
\end{itemize}

\paragraph{Metrics}
As molecular dynamics(MD) data are not included in our setting, we primarily adopt Template Modeling Score(TM-score) \citep{zhang2005tm} and Root-Mean-Square Deviation(RMSD) as evaluation metrics to assess the structural accuracy of \method~and competing baselines. 
To mitigate the potential bias introduced by the default structural preference of AlphaFold3 \citep{abramson2024accurate} in prediction two conformations, we compute TM-scores separately with respect to the AlphaFold3 preferred conformation and the alternative conformation, following the evaluation protocol in \citep{kalakoti2026afsample3}. In this setting, the TM-score with respect to the alternative conformation is particularly important, as it better reflects the ability of a method to capture non-dominant structural states.

\begin{figure*}[t]
\begin{center}
\includegraphics[width=0.99\textwidth]{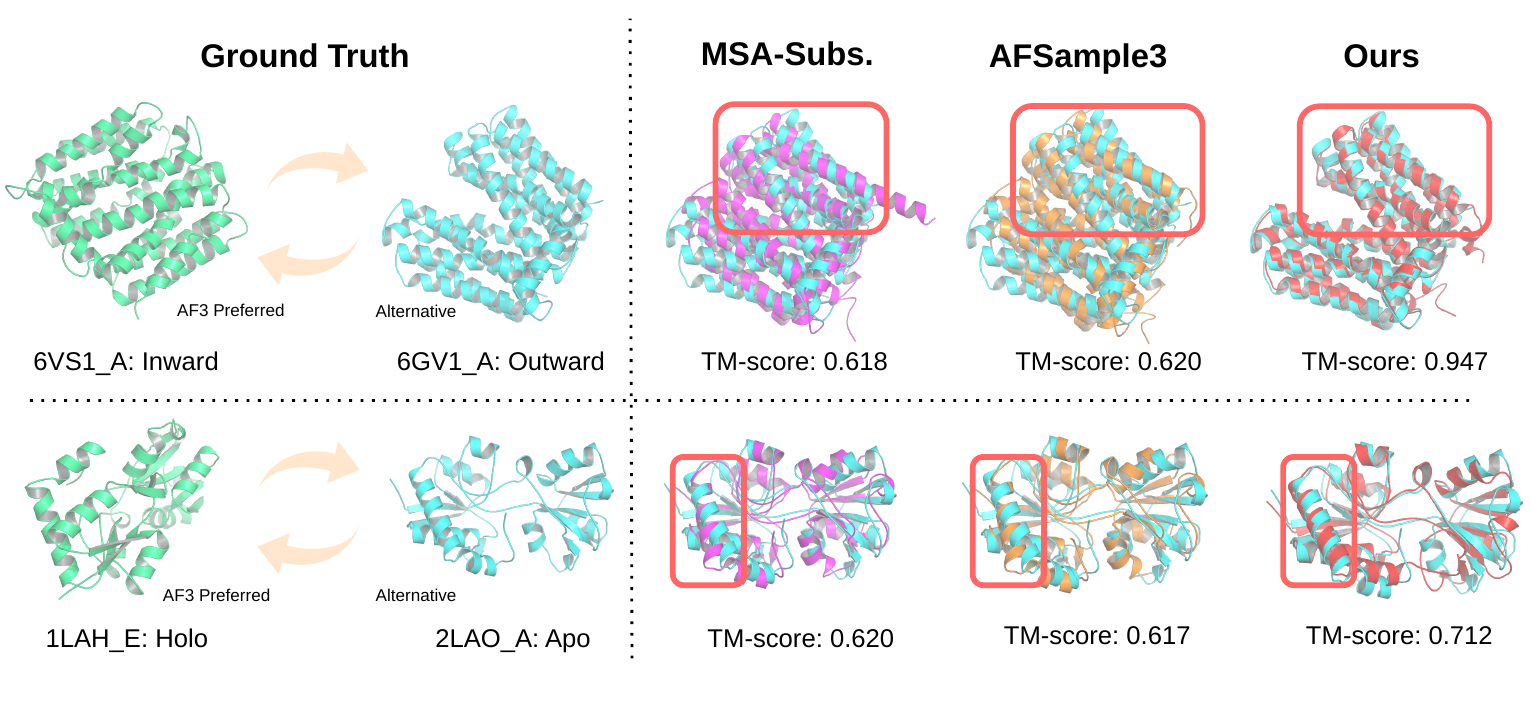}
\end{center}
\caption{Case Study of conformation changing pairs: transporter MdfA(upper) and Salmonella typhimurium LAO binding protein(lower). Detailed information refer to Appendix \ref{app:struct_anna}.
}
\label{fig:struct_case_2}
\end{figure*}

As shown in Table~\ref{tab:results_main_4dataset_10samples}, \method~achieves best performance on most evaluation settings, outperforming both MSA-based and structure-based baselines in predicting the preferred as well as the alternative conformations. This advantage remains stable across all four functional protein subsets, demonstrating the strong generalization ability of \method~across diverse conformational switching states.
% Furthermore, Figure~\ref{fig:tm_sample_curve} illustrates how performance evolves as the folding budget increases. 
% Notably, \method~achieves comparable or superior accuracy compared to competing methods with significantly fewer sampling runs. This result indicates that \method~reduces the computational cost required to discover alternative structural states. 
Beyond global metrics, qualitative analysis of the 3D structures further reveals that \method~produces conformations with better local agreement to the ground truth. 
In particular, key secondary structure elements—especially $\alpha$ helices—are more accurately recovered. As highlighted in the red-box regions in Figure \ref{fig:struct_case_2}, our predictions exhibit clearer and more precise helix orientations compared to competing methods, which often suffer from distortion or misalignment in these regions.

\begin{wraptable}{r}{0.5\textwidth}
\centering
\caption{Mean MAE (mean absolute error) across IDPs between 3 properties: Pairwise Distance (PwD.), Radius of gyration (Rg.) and Contact map (Cp.). The top-performing method is \textbf{bolded} and the second-best result is \underline{ underlined}.}
\vskip 0.1in
\label{tab:idp}
\resizebox{0.5\textwidth}{!}{
\begin{tabular}{c c c c}
\toprule
\textbf{Method} & \textbf{PwD.$\downarrow$} & \textbf{Rg.$\downarrow$} & \textbf{Cp.$\downarrow$} \\
\midrule

\multicolumn{4}{c}{\textit{Structure-based}} \\
\midrule

ProtTeX 
& 9.061 
& 4.280 
& 0.173 \\
ESM-Diff 
& 8.048  
& 4.231  
& 0.151 \\
\midrule

\multicolumn{4}{c}{\textit{MSA-based}} \\
\midrule

AF-Cluster
& 8.769  
& 4.955  
& 0.158  \\
MSA-Subs. 
& 7.649 
& \textbf{3.915} 
& 0.132 \\
AFSample2
& \underline{7.603}
& 4.200
& \textbf{0.127} \\
AFSample3 
& 7.782
& 4.267 
& 0.131 \\
\cellcolor{gray!12} \textbf{\method}
& \cellcolor{gray!12} \textbf{7.361}
& \cellcolor{gray!12} \underline{4.003}
& \cellcolor{gray!12} \textbf{0.127} \\
\bottomrule

\end{tabular}
}
\end{wraptable}
\vspace{2pt}

\subsection{Prediction of intrinsically disordered proteins}
Next, \method~is extended to predict changing ensembles of intrinsically disordered proteins, which are believed to be abundant in nature, but without 
adopting a single well-defined structure \citep{oldfield2014intrinsically, trivedi2022intrinsically}.

\paragraph{Metrics}
Since IDPs do not have a fixed or stable tertiary structure under normal conditions, alignment-based metrics such as TM-score or RMSD are not suitable. Instead, following \citep{lu2024structure}, mean absolute error(MAE) is calculated to describe the deviation between generated ensembles and experimental structural data. Three properties are calculated and compared between in-silico predicted structure and structure ensembles in dataset: pairwise distance, radius of gyration and contact map. Detailed information of IDP datasets and metrics are included in Appendix \ref{app:idp-dataset}, \ref{app:metrics}.

From Table~\ref{tab:idp}, \method~consistently achieves competitive performance across all ensemble-level statistics, showing its prospect in exploring conformation ensembles while reserving experimental-aligned properties.

\subsection{Case Study: Multi-Conformational BPTI}

Bovine pancreatic trypsin inhibitor (BPTI) serves as a representative landscape for \method~to capture multiple conformational states. Comprising 5 established structures \citep{huber1974structure, brooks1983harmonic}, common methods failed on the recognition of remote cluster 3. As shown in Table \ref{table:bpti}, \method~successfully covers most of the known conformational clusters and achieves superior performance. In particular, \method~demonstrates an advantage in recovering the difficult Cluster 3 state, highlighting its strong capability in exploring diverse protein conformational spaces.

\subsection{Ablation Study}

% To thoroughly validate the effectiveness of both the unified action space and the proposed search strategy, we conduct comprehensive ablation studies from two complementary perspectives. Firstly, as shown in Table~\ref{tab:ablation_multi_dataset}, progressively restricting the available MSA editing operations consistently leads to performance degradation. This trend confirms that each operation contributes positively to the final prediction quality. In the synergistic combination of a minimal yet expressive set of actions, \method~collectively expands the searchable MSA space and enables more effective exploration during the folding process. Secondly, \method~is compared with standard search algorithms, including Depth-First Search (DFS) and Breadth-First Search (BFS), which operate over the same action space but without reward guidance or belief-state reasoning. As shown in Table~\ref{tab:ablation_search_strategy}, both DFS and BFS exhibit clear performance drops compared to \method. This gap demonstrates that naive traversal of the MSA space is insufficient. In contrast, \method~benefits from its feedback-driven, multi-step reasoning framework, where reward signals and belief-aware exploration guide the search toward more promising regions. 

To validate the effectiveness of the unified action space and the proposed search strategy, we conduct ablation studies from two perspectives. First, as shown in Table~\ref{tab:ablation_multi_dataset}, progressively restricting MSA editing operations leads to consistent performance degradation, indicating that each operation contributes to prediction quality. The combination of a minimal yet expressive action set enables \method~to expand the searchable MSA space and improve exploration during folding. Second, we compare \method~with standard search algorithms, including Depth-First Search (DFS) and Breadth-First Search (BFS), applied to the same action space without reward guidance or belief-state reasoning. As shown in Table~\ref{tab:ablation_search_strategy}, both methods perform worse than \method, demonstrating that naive traversal is insufficient. In contrast, \method~leverages feedback-driven, multi-step reasoning to guide exploration toward more promising regions.

\section{Related Works}
% drop to final/ back

\subsection{MD simulation and MD-data based Protein Dynamics}
Molecular dynamics (MD) simulations provide a physically grounded approach to exploring protein conformational landscapes by explicitly modeling atomic interactions over time. However, their practical application is fundamentally limited by the high computational cost and the difficulty of adequately sampling high-dimensional energy landscapes. Recent works attempt to amortize this cost by training deep generative models on MD trajectories, such as AlphaPPImd~\citep{wang2024exploring}, idpGAN~\citep{janson2023direct} and AI$^2$BMD~\citep{wang2024ab}. While these methods can reproduce physically plausible motions, they inherit several intrinsic limitations from MD data. First, MD simulations are biased toward low-energy states and may fail to capture rare but functionally important conformations due to insufficient sampling. Second, the generated conformational distributions are tied to the simulated trajectories of individual sequences, lacking the evolutionary diversity observed across homologs.

% wang2024ab

\subsection{Structural generative model in Conformation Prediction}
Recent advances in generative modeling, including diffusion and flow-matching approaches, have enabled the direct sampling of diverse protein conformations. Methods such as EigenFold~\citep{jing2023eigenfold}, ConfDiff~\citep{wang2024protein} incorporate physical priors or energy-based constraints to improve the realism of generated structures. Other works, including BioEmu~\citep{lewis2025scalable} and DiG~\citep{zheng2024predicting}, further leverage large-scale or specialized datasets to model broader protein dynamics. Despite these advances, such approaches typically require substantial additional training and rely on carefully designed conditioning signals, such as secondary structures, to guide generation.

\section{Conclusion}
% The point of view of searching opens up new possibilities of the same problem where we believe self-evolving algorithms and environmental feedback could be imported to conformation prediction to gradually enhance accuracy when folding budgets grows. Given a fixed folding budgets(sampling time of AlphaFold3 \citep{abramson2024accurate}) $n$, each method are required to propose self-selected or self-designed sub-MSAs based on all or at least most previous trails. 

% In this work, we revisit protein conformation prediction from a fundamentally different perspective by casting it as a combinatorial search problem in MSA space. To enable this, we introduce a unified and minimal action space for MSA manipulation, which serves as the foundation for systematic exploration. Building upon this formulation, we develop a feedback-driven multi-step reasoning framework that allows large language models to operate as adaptive search policies, iteratively proposing, evaluating, and refining MSA modifications at test time. After verification in a great number of conformation changing protein categories and several classic cases, \method~received general improvement in finding alternative conformation in only a few folding samples. These establishes a new direction for integrating structured search and reasoning into biological sequence modeling.

We reformulate protein conformation prediction as a combinatorial search problem in MSA space and introduce a unified, minimal action space for systematic exploration. Building on this, we propose a feedback-driven multi-step reasoning framework that enables large language models to act as adaptive search policies at test time. Experiments across diverse protein categories and representative cases show that \method~consistently improves the discovery of alternative conformations with only a few folding samples, suggesting a promising direction for integrating LLM-based structured search and reasoning into biological sequence modeling and structure prediction.

% 认为 feedback这一点难以解决，先不提
% Secondly, \method~involves a typical benchmark as environment feedback, i.e. RMSD calculated from default AlphaFold3 predicted structure, which encourages model to explore boarder areas. In other sub-fields, alternative benchmarks may plays the same role.

\section{Broader and Social Impacts}
\label{impacts}
As the study focuses on the technique of protein conformation prediction, its impact may lie in biological scientific discovery, especially alternative protein conformations. Furthermore, the study highly reduce the budgets for finding valid protein conformations, which would possibly boost the pipeline of drug discovery and synthetic biology production.

\section{Acknowledgments}
\label{acknowledgments}
This work is supported by the Natural Science Foundation of China (Grant No. 62376133) and sponsored by
Beijing Nova Program (20240484682).
We thank all the co-authors for their contribution and hard-work. In addition, insightful suggestions and help are valued from Yangyang Xu, Yuxuan Song, Lihao Wang, Botian Wang and Zhicheng Cai according to this research project.

\bibliography{refs}
\bibliographystyle{unsrtnat}

% \section*{References}

% References follow the acknowledgments in the camera-ready paper. Use unnumbered first-level heading for
% the references. Any choice of citation style is acceptable as long as you are
% consistent. It is permissible to reduce the font size to \verb+small+ (9 point)
% when listing the references.
% Note that the Reference section does not count towards the page limit.
% \medskip

% {
% \small

% [1] Alexander, J.A.\ \& Mozer, M.C.\ (1995) Template-based algorithms for
% connectionist rule extraction. In G.\ Tesauro, D.S.\ Touretzky and T.K.\ Leen
% (eds.), {\it Advances in Neural Information Processing Systems 7},
% pp.\ 609--616. Cambridge, MA: MIT Press.

% [2] Bower, J.M.\ \& Beeman, D.\ (1995) {\it The Book of GENESIS: Exploring
%   Realistic Neural Models with the GEneral NEural SImulation System.}  New York:
% TELOS/Springer--Verlag.

% [3] Hasselmo, M.E., Schnell, E.\ \& Barkai, E.\ (1995) Dynamics of learning and
% recall at excitatory recurrent synapses and cholinergic modulation in rat
% hippocampal region CA3. {\it Journal of Neuroscience} {\bf 15}(7):5249-5262.
% }

\clearpage
\appendix
\section{Mathematical Explanation}
\label{app:proof}

\subsection{Distribution shift of row addition}

\begin{theorem} Row addition operation shifts the empirical distribution of the MSA:

\begin{equation}
p_{M'} = \frac{N}{N+\Delta N} p_M + \frac{\Delta N}{N+\Delta N} p_{\widetilde{M}}
\end{equation}

\label{proposition:linear_shift}
\end{theorem}

\paragraph{Proof. of Proposition \ref{proposition:linear_shift}}
Let the empirical distribution induced by an MSA $M \in \Sigma^{N \times L}$ be defined as:
\[
p_M(x) = \frac{1}{N} \sum_{i=1}^N \mathbf{1}(M_{i,:} = x),
\]
where $x \in \Sigma^L$ denotes a sequence and $\mathbf{1}(\cdot)$ is the indicator function.

After applying the row-adding operation, we obtain:
\[
M' =
\begin{bmatrix}
M \\
\widetilde{M}
\end{bmatrix}, \quad \widetilde{M} \in \Sigma^{\Delta N \times L}.
\]
Thus, the empirical distribution of $M'$ becomes:
\[
p_{M'}(x) = \frac{1}{N + \Delta N} \left( \sum_{i=1}^N \mathbf{1}(M_{i,:} = x) + \sum_{j=1}^{\Delta N} \mathbf{1}(\widetilde{M}_{j,:} = x) \right).
\]

Rearranging terms, we obtain:
\[
p_{M'}(x)
= \frac{N}{N+\Delta N} \cdot \frac{1}{N} \sum_{i=1}^N \mathbf{1}(M_{i,:} = x)
+ \frac{\Delta N}{N+\Delta N} \cdot \frac{1}{\Delta N} \sum_{j=1}^{\Delta N} \mathbf{1}(\widetilde{M}_{j,:} = x).
\]

Therefore,
\[
p_{M'}(x) = \frac{N}{N+\Delta N} p_M(x) + \frac{\Delta N}{N+\Delta N} p_{\widetilde{M}}(x).
\]

This shows that the new distribution is a convex combination of the original MSA distribution and the generated sequence distribution, which completes the proof.
\hfill $\square$

\subsection{Coverage of Single-Action Space}
\paragraph{Explanation of Proposition \ref{proposition:action_space}}
In this section, we provide a constructive justification for Proposition \ref{proposition:action_space} that the proposed composed action space subsumes commonly used single-operation transformations.

We consider four representative classes of single operations: MSA shadowing (row selection), MSA clustering (row clustering), column masking, and amino acid (AA) mutation. We show that each of them can be covered or strictly generalized by our primitive actions.

\textbf{Row operations: shadowing and clustering.}  
Both MSA shadowing and MSA clustering operate along the sequence (row) dimension. Shadowing explicitly selects a subset of sequences, while clustering reduces redundancy by grouping similar sequences and keeping representatives.

Our row deletion operator $a_{\text{row-del}}$ directly performs subset selection:
\[
M' = M[\mathcal{I}, :], \quad \mathcal{I} \subset \{1, \dots, N\}
\]
which is sufficient to simulate shadowing. Moreover, clustering can be viewed as selecting representative sequences from clusters, which can also be approximated by appropriate row selection. By offering a single operator $a_{\text{row-del}}$, language model is capable to conduct clustering, filtering, representative detecting and other options which could be implemented by coding in virtual environment.

\textbf{Column operation: masking.}  
MSA masking modifies residue identities at specific positions across sequences, which corresponds to operations along the column dimension. Our column masking operator \(a_{\text{col-mask}}\) applies masking at the full-column level:
\[
M'_{i,j} =
\begin{cases}
X, & j \in \mathcal{J} \\
M_{i,j}, & \text{otherwise}
\end{cases}
\]
This directly captures the effect of column-wise masking. Iterative applications further allow flexible masking patterns, hence covering standard MSA masking procedures.

\textbf{Amino acid mutation via generative modeling.}  
Single or multiple amino acid mutations modify residue identities at selected positions within sequences. Instead of explicitly defining mutation operators, we leverage the row adding operator \(a_{\text{row-add}}\), which samples new sequences from a protein language model:
\[
\widetilde{M} \sim p_{\text{PLM}}(\cdot \mid M)
\]

Modern protein language models used for protein family design are trained to generate diverse yet plausible sequences conditioned on an input MSA. As a result, the generated sequences implicitly explore a mutation space that is strictly larger than predefined single-site or multi-site mutation rules.

Therefore, AA mutation operations can be viewed as a restricted subset of the sequence variations induced by \(a_{\text{row-add}}\).

Note that we only claim that the designing space of protein language model covers the space of single residue variants, and in most times, explores large mutation space than multiple step direct mutation methods. There may exists mutations that can't generated by protein language model(e.g. completely different sequence). However, those sequence are not considered useful information to expand current protein family.

\subsection{Composition of actions}
At each iterative searching step, we claim a composition of three MSA operations is conducted on current MSA state in Equation \ref{eq:compose}: $a = a_{\text{col-mask}} \circ a_{\text{row-add}} \circ a_{\text{row-del}}$. Here we wanted to clarify that any MSA transformation $T$ is conducted on composed action $a$. However, language model can explicitly choose $\mathcal{I} = \{1,\dots,N\}$ or $\mathcal{J} = \emptyset$, resulting in no effect during $a_{row-del}$ or $a_{col-mask}$. For $a_{row-add}$, we explicitly restrict $\Delta N \le 0.1 N$ to avoid rapid distributional shift in single step.

\section{More Related Work}
\label{app:more-related-works}

\subsection{Recursive Language Model}
Recursive Language Model(RLM) \cite{zhang2025recursive} is a general inference strategy where language models can decompose and recursively interact with their long input context as a variable. RLM releases more potential of language model by programmatically switching context library in arbitrary REPL workflows. As a variants of Test-Time-Scaling, RLM allows models to think at overall global level and make call-backs to smaller LLM, resulting in new schemes of chunking and adaptively recursion. In our study, RLM would serve to be an important backbone, ensembling model to handle long MSA context and tool calls.

\subsection{Tree of Thought}
First proposed by \citep{yao2023tree}, tree of thoughts is a searching paradigm through a combinatorial problem space. Unlike single sequential chain of thought(CoT), tree of though(ToT) allows language models to explore multiple reasoning paths while keeping a balance between reasoning efficiency and depth. In addition to theoretical backgrounds, the framework of ToT has been used to solve downstream applications like suzudo puzzles\citep{long2023large}, language QAs\citep{mo2024tree} \citep{silva2024application} and creative writings\citep{yao2023tree}. In this study, we found that the "tree of thought" concept much aligned to the recursive nature of RLM.

\subsection{Protein In-Context Learning}

Large Language Models have the capability to learn from a few highly related context examples, so does protein language model and structure prediction model. Both protein understanding designing benefits from in-context information, especially for sequence-level retrieved MSAs \citep{wu2025rethinking} and structure-level templates. Therefore, researchers has been prompting structure prediction models like AlphaFold and ESMFold with manually enhanced co-evolutionary contexts\citep{gong2025steering} \citep{lv2025amix}.  This seems to be an alternative way than model parameter scaling in application scenario of specific protein.

\subsection{MSA-based method in conformation prediction}

A growing line of work has explored MSA manipulation strategies to improve structure prediction and promote conformational diversity. Early approaches focus on filtering and pruning MSAs based on sequence similarity or confidence \citep{zhang2026assessment, yuan2026casp16} scores to reduce redundancy. Subsequent methods, such as MSA subsampling~\citep{del2021sampling} and AF-cluster~\citep{wayment2024predicting}, demonstrate that carefully selected subsets of sequences can retain predictive power while enabling the discovery of alternative conformations. Other approaches, including the AFSample series~\citep{kalakoti2025afsample2, kalakoti2026afsample3}, introduce stochastic perturbations such as column masking to weaken dominant evolutionary signals and encourage structural diversity.

\paragraph{Experimental-data-guided optimization of AlphaFold latent representations.}

A complementary line of work incorporates non-MD experimental measurements into the latent or intermediate representations of protein structure-prediction models to steer inference toward experimentally supported conformations. AlphaLink~\citep{stahl2023protein} incorporates photo-crosslinking mass-spectrometry restraints into OpenFold's pair representation, allowing the Evoformer to combine sparse experimental contacts with coevolutionary information from the MSA. ~\citep{fadini2026alphafold} propose ROCKET, which directly optimizes AlphaFold2/OpenFold MSA cluster profiles against X-ray crystallographic and cryo-EM likelihoods to explore experimentally supported structural variation. ~\citep{yu2026experimental} develop AlphaSAXS, which introduces SAXS-derived pair-distance distributions through dedicated attention modules acting on both the MSA and pair representations of an AlphaFold-like architecture. ~\citep{maddipatla2026inference} further formulate experiment-grounded ensemble generation as inference-time optimization over AlphaFold3 latent representations, combining structural and force-field priors with experimental likelihoods and Boltzmann-weighted sampling. Collectively, these studies demonstrate that experimental observations can reshape the intermediate representations of pretrained structure-prediction models.

\section{Detailed Implementation of \method}
\label{app:implement}

\subsection{Recursive Sub-Calls}
To conduct multi-step reasoning and guidance of environmental feedback, \method's MSA searching process is implemented with Recursive Language model \citep{zhang2025recursive}. As described in Appendix \ref{app:more-related-works}, RLM brought convenience to MSA-operation language model: 1) Directly MSA editing in REPL environment: MSA is constructed as a local long variable. 2) Recursive sub-calls: the language model can complete code like this to spawn a sub-RLM, which recursively considers the current MSA as a starting point and keeps the searching process running until the max depth is reached.

\begin{lstlisting}
result = rlm_query(prompt= "....")
\end{lstlisting}

where sub-rlm wil continues editing on local variable MSA matrix. When max-depth reached, \textit{rlm\_query} degenerated into simple \textit{llm\_query}.

\subsection{PLM Tools}
As implement for action row-adding, protein language model is involved to generate virtual MSA based on current selected MSA. The task is considered as protein family design, which perform new protein sequence similar to existing sequences(MSA) as condition. Among protein language models capable, we choose AMix-1.0 as a powerful example due to its systematic scaling law analysis assemble to LLM and strong in-silico and wet-lab verifications. In our study, AMix-1.0 is decorated as a sequence generating tool according to language model, which is :

\begin{lstlisting}
v_MSA = plm_query(MSA= current_MSA, n_samples=n)
\end{lstlisting}

where $current\_MSA \in \Sigma^{N \times L}$, $v\_MSA \in \Sigma^{n \times L}$

\section{Algorithm}
\label{app:algo}
\method's searching exploration algorithm is shown in Algorithm. \ref{alg:tot_beam_msa}. To balance the extent of searching depth and width, beam search is considered using a prioritized queue structure.

\begin{algorithm}[t]
\caption{\method~Conformation Search}
\label{alg:tot_beam_msa}
\begin{algorithmic}[1]
\REQUIRE 
Initial MSA $M_0$ ,
Language model $p_\theta$,
MSA state generator $G(\cdot)$,
Candidate number $k$,
Folding model $p_F$,
Historical information $\mathcal{H}$,
Anchor Set $\mathcal{B}$
Maximum searching depth $D$,
Total folding budgets $n$,
RMSD threshold $\delta$

\ENSURE 
% (all $n$ folding attempts)
Full search trajectory $\mathcal{T} = [M_0, M_1, \dots, M_n]$ 

\STATE Initialize $\mathcal{T} \leftarrow [s_0]$, $s_0 = M_0$, $y_0 \sim p_F(\cdot \mid M_0)$, $c \leftarrow 1$, $\mathcal{H} \leftarrow \{ (\emptyset, 0) \}$, $\mathcal{B} \leftarrow \{ y_0 \}$
\STATE Initialize depth-prioritized queue $\mathcal{Q}$ (sorted by: 1. depth descending; 2. $V(s)$ descending)
\STATE Initialize state: $\text{push}(\mathcal{Q}, (s_0, \text{depth}=0, V(s_0)=0))$

\WHILE{$c < n$ \textbf{and} $\mathcal{Q} \neq \emptyset$}
    % Pop highest-priority state
    \STATE $(\hat{s}, d_{\hat{s}}, V_{\hat{s}}) \leftarrow \text{pop}(\mathcal{Q})$
    
    % 核心限制：超过最大深度 D → 不扩展，回溯
    \IF{$d_{\hat{s}} \geq D$}
        \STATE \textbf{continue}
    \ENDIF
    
    % 生成新候选 MSA 状态
    \STATE $\mathcal{C} \leftarrow G(p_\theta, \hat{s}, k, \mathcal{H})$
    \FORALL{$s \in \mathcal{C}$}
        % Folding
        \STATE $y_s \sim p_F(\cdot \mid s)$
        \STATE $V_s = \min_{y'\in \mathcal{B}} RMSD(y_s,y')$
        \STATE $d_s = d_{\hat{s}} + 1$
        \STATE $\text{push}(\mathcal{Q}, (s, d_s, V_s))$
        % Add to trajectory
        \STATE $\mathcal{T} \leftarrow \mathcal{T} \cup \{s\}$
        \STATE $c \leftarrow c + 1$
        \STATE $\mathcal{H} \leftarrow \mathcal{H} \cup (s, V_s)$
        \IF{$V_s \ge \delta$}
            \STATE $\mathcal{B} \leftarrow \mathcal{B} \cup y_s$
        \ENDIF
        \IF{$c \geq n$}
            % budget exhausted
            \STATE \textbf{Break}
        \ENDIF
    \ENDFOR
\ENDWHILE

\RETURN Full search trajectory $\mathcal{T}$
\end{algorithmic}
\end{algorithm}

\section{Datasets}
\label{app:datasets}

\subsection{Custom dataset for conformation changing pairs}
We used MSAs offered by \citep{kalakoti2025afsample2}, otherwise MSA are retrived from UniRef100 \citep{suzek2007uniref} dataset) under ColabFold \citep{mirdita2022colabfold} pipeline.
After collection of all protein conformation pairs from \citep{jing2023eigenfold}, \citep{lu2024structure} and \citep{kalakoti2025afsample2}, we remove a few protein targets due to lack of searched MSA sequences(less than 10 matches in UniRef100 \citep{suzek2007uniref} dataset). For proteingym benchmark, all protein MSAs undergoes a similarity pre-filtering stages following \citep{truong2023poet}. MSA aligned sequence that have less than 10\% similarity with protein target are removed to ensure MSA quality. 

For all proteins and their PDB-IDs, please refer to Table \ref{app:dataset_oc23}, \ref{app:dataset_tp16}, \ref{app:dataset_apo_holo}, \ref{app:dataset_apo_holo_2}, \ref{app:dataset_fold_switch_1}, and \ref{app:dataset_fold_switch_2} .

% \begin{figure*}[t]
% \begin{center}
% \includegraphics[width=0.95\textwidth]{figs/main_curve.pdf}
% \end{center}
% \caption{Best Matching TM-score with different folding samples (budgets). \method~shows its efficiency in searching alternative conformations against baselines.
% }
% \label{fig:tm_sample_curve}
% \end{figure*}

\begin{table*}[t]
\centering
\caption{Ablation study on restricted action space. Each action positively contributes to overall searched trajectory in MSA Space.}
\label{tab:ablation_multi_dataset}

\resizebox{\textwidth}{!}{
\begin{tabular}{c ccc cc cc cc cc}
\toprule

\multirow{2}{*}{\textbf{Method}}
& \multicolumn{3}{c}{\textbf{Action Space}}
& \multicolumn{2}{c}{\textbf{Open-Close}}
& \multicolumn{2}{c}{\textbf{In-out}}
& \multicolumn{2}{c}{\textbf{Apo-Holo}}
& \multicolumn{2}{c}{\textbf{Fold-Switch}} \\

\cmidrule(lr){2-4}
\cmidrule(lr){5-6}
\cmidrule(lr){7-8}
\cmidrule(lr){9-10}
\cmidrule(lr){11-12}

& \textbf{Row-del.} & \textbf{Col-mask} & \textbf{Row-add.}
& \textbf{Pref.} & \textbf{Alter.}
& \textbf{Pref.} & \textbf{Alter.}
& \textbf{Pref.} & \textbf{Alter.}
& \textbf{Pref.} & \textbf{Alter.} \\

\midrule

\multirow{3}{*}{\textbf{\method}}

& \checkmark &  & 
& \textbf{0.941} & 0.841
& 0.855 & 0.625
& 0.888 & 0.792
& 0.800 & 0.650 \\

& \checkmark & \checkmark & 
& 0.936 & 0.849
& 0.849 & 0.651
& \textbf{0.895} & 0.793
& 0.851 & \textbf{0.683} \\

& \cellcolor{gray!12} \checkmark & \cellcolor{gray!12} \checkmark & \cellcolor{gray!12} \checkmark
& \cellcolor{gray!12} 0.940 & \cellcolor{gray!12} \textbf{0.854}
& \cellcolor{gray!12} \textbf{0.861} & \cellcolor{gray!12} \textbf{0.665}
& \cellcolor{gray!12} 0.888 & \cellcolor{gray!12} \textbf{0.797}
& \cellcolor{gray!12} \textbf{0.852} & \cellcolor{gray!12} \textbf{0.683} \\

\bottomrule
\end{tabular}
}

\end{table*}

\subsection{PED data for IDPs}
\label{app:idp-dataset}
Following \citep{lu2024structure}, we import IDPs from PED database \citep{lazar2021ped}. Among all 115 proteins, we filtered it to 103 targets after removal orphan sequence and those which fails to endure AF\_cluster \citep{wayment2024predicting} pipeline, that is PED00009, PED00166, PED00204, PED00205, PED00278, PED00294, PED00302, PED00303, PED00348, PED00393, PED00493, PED00500.

\section{Experimental Details}
\label{app:exp}

\subsection{Baselines}

Detailed information about metrics, reproduce links and applications are shown in Table \ref{tab:baseline_comparison}. 

\begin{table}[htbp]
\centering
\caption{Detailed information and implement link for baseline methods}
\label{tab:baseline_comparison}
\resizebox{\textwidth}{!}{
\begin{tabular}{ccccc}
\toprule
\textbf{Method} & \textbf{Metrics} & \textbf{Links} & \textbf{Application} & \textbf{Reference} \\
\midrule
ProtTeX     & ROUGE-L, TM-score, RMSD & \href{https://github.com/mzc2113391/ProtTeX}{\faGithub} \href{https://huggingface.co/mzcwd/ProtTeX}{\includegraphics[width=0.4cm]{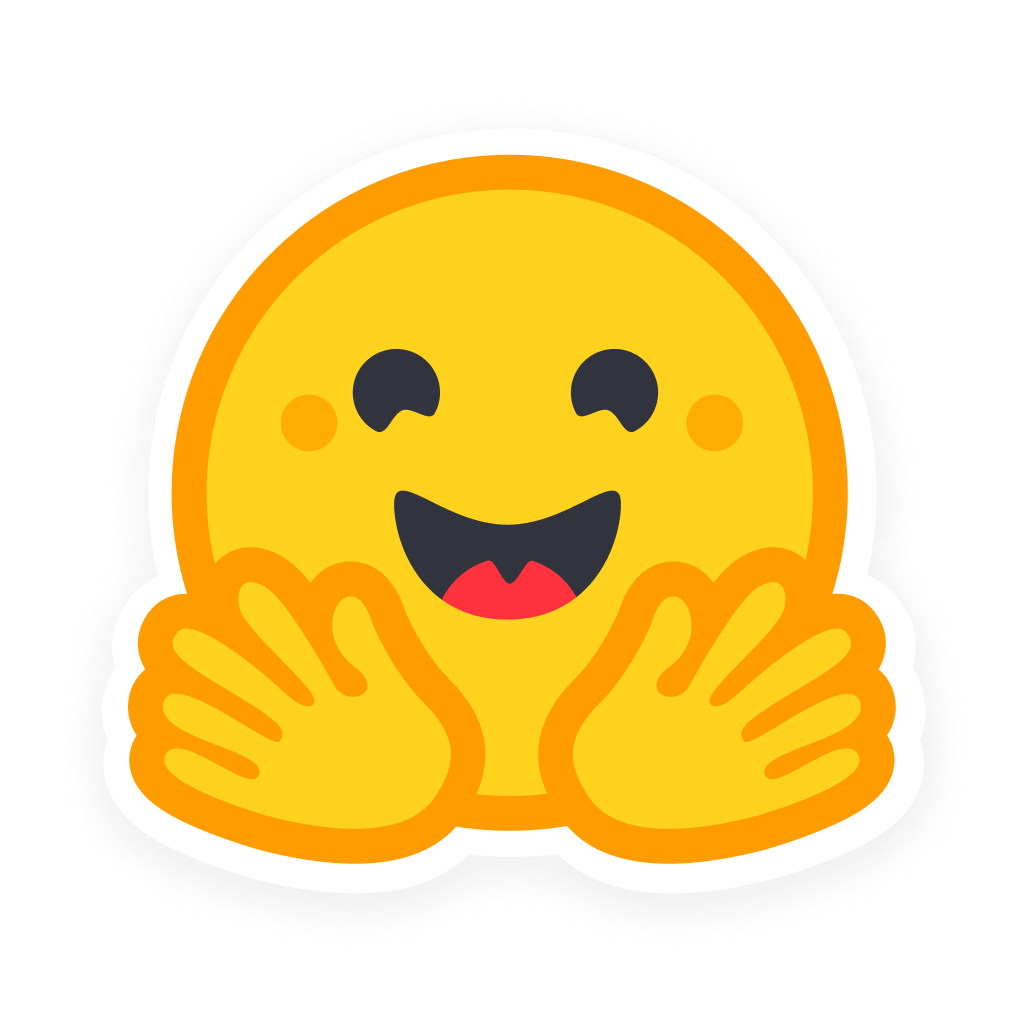}} & Protein QA, Conformation Prediction, Function Annotation & \citep{ma2025prottex}  \\
ESM-Diff    & TM-score, RMSD, JS div., MAE & \href{https://github.com/lujiarui/esmdiff}{\faGithub} & Conformation Prediction of apo-holo fold-switch protein pairs and IDP  & \citep{lu2024structure} \\
AF\_cluster & RMSD, plDDT, PCA & \href{https://github.com/HWaymentSteele/AF_Cluster}{\faGithub} & Condormation Prediction of fold-switch proteins & \citep{wayment2024predicting} \\
MSA-Subs. & TM-score, RMSF, RMSD & \href{https://github.com/delalamo/af2_conformations}{\faGithub} & Conformation Prediction of transporters and G-protein coupled receptors & \citep{del2021sampling} \\
AFSample2 & TM-score, RMSF & \href{https://github.com/wallnerlab/AFsample2}{\faGithub} & conformational change of open-closed state and transport proteins & \citep{kalakoti2025afsample2} \\
AFSample3 & Pref.TM, Alter.TM & \href{https://github.com/wallnerlab/afsample3}{\faGithub} & General Conformation Prediction & \citep{kalakoti2026afsample3} \\
\bottomrule
\end{tabular}
}
\end{table}

\subsection{Hyper-parameters}
Each protein targets are expected to generate 10 ensembles for all experiments. 
% Results of choosing different number of samples could be seen in Figure \ref{fig:tm_sample_curve}. 
For \method's search itself, max MSA depth starts with 15,360, which is 3 times of max MSA depth from MSA-Subs. \citep{del2021sampling} to enable boarder space search. Minimal MSA depth is set to 16 to avoid degeneration to single sequence. All attempts that violates depth regulation are leaf-cut.

For protein language model, that is, AMix-1.0-650M \citep{lv2025amix}, generate config as follows:
\begin{itemize}
    \item \textbf{sample\_t = 0.7} For a model of protein family design, $t \in [0, 1]$ controls of how similar generated sequence according to input MSA. Default set to 0.6, here we think 0.7 is enough to ensure virtual MSA quality in practice.
    \item \textbf{batch\_size = 64} A normal batch size to form a stable tool.
    \item \textbf{sample\_step = 500} Default sample step recommanded by \citep{gong2025steering}.
\end{itemize}

The default searching depth of recursive language model is set to 5. In IDP experiemnts, we set depth=1 to encourage model to kept exploring on bigger MSAs.

For RMSD threshold $\delta$ when updating candidates set, we use 1.0 $\mathring{A}$ for BPTI experiments while default value of 5.0 $\mathring{A}$ for other experiments.

\subsection{Computational Resources}
All experiment conducted on NVIDIA-A100 with cuda version 12.8, including folding based on Protenix \citep{bytedance2025protenix}(an open-source reproduction of AlphaFold3) and vitual MSA generating based on AMix-1.0 \citep{lv2025amix}. For Language model, we use API calling for Claude-Sonnet-4.6.

\subsection{Evaluation metrics}
\label{app:metrics}

\paragraph{RMSD(Root-Mean-Square Deviation)} For a protein of $N$ residues, given predicted coordinates ($\{x_i\}_{i=1}^N$) and reference coordinates ($\{y_i\}_{i=1}^N$), RMSD is computed as:
\[
\text{RMSD} = \sqrt{\frac{1}{N} \sum_{i=1}^N | x_i - y_i |^2}.
\]

\paragraph{TM-score(Template Modeling Score)} 
\[
\text{TM-Score} = \max \left[ \frac{1}{L_{\text{ref}}} \sum_{i=1}^{L_{\text{ali}}} \frac{1}{1 + (d_i/d_0(L_{\text{ref}}))^2} \right],
\]

where $d_i$ is the distance between aligned residues, $L_{\text{ref}}$ is the length of the reference protein, $L_{\text{ali}}$ is the number of aligned residues, and $d_0$ is a length-dependent normalization factor. 

In this study, we calculate Best of n value of TM-score following baselines. This is an oracle-style evaluation intended to measure whether a method can sample a target conformational state within a fixed folding budget. It does not address the separate problem of selecting the biologically relevant alternative conformation without experimental references.

\begin{wraptable}{r}{0.6\textwidth}
\centering
\caption{Ablation study on search strategy. Historical information and LLM decision contributions to \method's effectness.}
\vskip 0.1in
\label{tab:ablation_search_strategy}

\resizebox{0.6 \textwidth}{!}{
\begin{tabular}{c cc cc cc cc}
\toprule

\multirow{2}{*}{\textbf{Method}}
& \multicolumn{2}{c}{\textbf{Open-Close}}
& \multicolumn{2}{c}{\textbf{In-out}}
& \multicolumn{2}{c}{\textbf{Apo-Holo}}
& \multicolumn{2}{c}{\textbf{Fold-Switch}} \\

\cmidrule(lr){2-3}
\cmidrule(lr){4-5}
\cmidrule(lr){6-7}
\cmidrule(lr){8-9}

& \textbf{Pref.} & \textbf{Alter.}
& \textbf{Pref.} & \textbf{Alter.}
& \textbf{Pref.} & \textbf{Alter.}
& \textbf{Pref.} & \textbf{Alter.} \\

\midrule

DFS
& 0.933 & \textbf{0.856}
& 0.846 & 0.648
& 0.885 & 0.804
& 0.832 & 0.666 \\

BFS
& 0.931 & 0.849
& 0.855 & \textbf{0.668}
& 0.887 & 0.795
& 0.843 & 0.673 \\

\cellcolor{gray!12} \textbf{\method}
& \cellcolor{gray!12} \textbf{0.940} & \cellcolor{gray!12} 0.854
& \cellcolor{gray!12} \textbf{0.861} & \cellcolor{gray!12} 0.665
& \cellcolor{gray!12} \textbf{0.888} & \cellcolor{gray!12} \textbf{0.806}
& \cellcolor{gray!12} \textbf{0.856} & \cellcolor{gray!12} \textbf{0.684} \\

\bottomrule
\end{tabular}
}

\end{wraptable}

\paragraph{Mean absolute error (MAE)}: For
each feature, we calculate the ensemble average for both the reference and generated samples, then
compute the MAE between them and average this value over the channels.

\paragraph{Pairwise distance}:
Pairwise distances are calculated between atoms, skipping three atoms between pairs. Following \citep{lu2024structure}, histograms with $N_{bin} = 50$ and pseudo-count of $\epsilon = 10^{-6}$ to avoid zero frequencies for slight smoothing.

\paragraph{Radius of gyration}:
This measures the root mean square distance of atoms from the center of mass. It quantifies how far, on average, the atoms are distributed from the center of mass of protein structure. 
\[
R_g = \sqrt{
\frac{\sum_{i=1}^{N} m_i \left\| \mathbf{r}_i - \mathbf{r}_{\text{cm}} \right\|^2}
{\sum_{i=1}^{N} m_i}
}
\]
where $N$ is the number of atoms, $m_i$ is the mass of atom $i$, $\mathbf{r}_i$ is the position vector of atom $i$, and $\mathbf{r}_{\text{cm}}$ is the center of mass:
\[
\mathbf{r}_{\text{cm}} =
\frac{\sum_{i=1}^{N} m_i \mathbf{r}_i}{\sum_{i=1}^{N} m_i}.
\]

\paragraph{Contact map}: Contact maps are calculated as the probability distribution over a 2D grid of pairwise distances. After calculation of pair-wise distance, a threshold of 8.0 \AA is applied to determine if two residues are in contact. As a result, the frequency of contacts across all conformations in the ensemble is normalized to create a probability distribution over the entire distance map. The contact probability between
residues i and j is given by:
\[
P_{contact}(i, j) = \frac{1}{N} \sum_{k=1}^N \mathbf{1}[{d^{(k)}(i, j) \le 8.0 \mathring{A}}]
\]
where $d^{(k)}(i, j) \in \mathbb{R}$ is the pairwise distance between residues $i$ and $j$ in conformation $k$, and $N$ is the number of conformations in the ensemble.

\subsection{Case Study of Conformation Switching Pairs}
\label{app:struct_anna}

\paragraph{MdfA (6VS1\_A and 6GV1\_A) }

The Escherichia coli multidrug transporter MdfA operates via a classic "rocker-switch" mechanism, actively pumping drugs out of the cell by alternating between extreme inward-outward conformations. Structural studies have successfully captured these two functional extremes: the inward-facing state (PDB: 6VS1\_A), where the binding cavity opens to the cytoplasm to capture incoming drugs \citep{wu2020structure}, and the outward-facing state (PDB: 6GV1\_A), which opens to the periplasm to expel them \citep{nagarathinam2018outward}. Comparing these distinct structural states allows researchers to dissect how protonation drives the large-scale reorientation of the substrate-binding pocket during the efflux cycle. Understanding these dynamic transitions provides a critical theoretical foundation for designing specific inhibitors to combat the growing threat of bacterial antimicrobial resistance.
% **参考文献：**
% 1. https://www.nature.com/articles/s41598-020-60332-8
% 2. https://www.nature.com/articles/s41467-018-06306-x

\begin{figure*}[t]
\begin{center}
\includegraphics[width=0.95\textwidth]{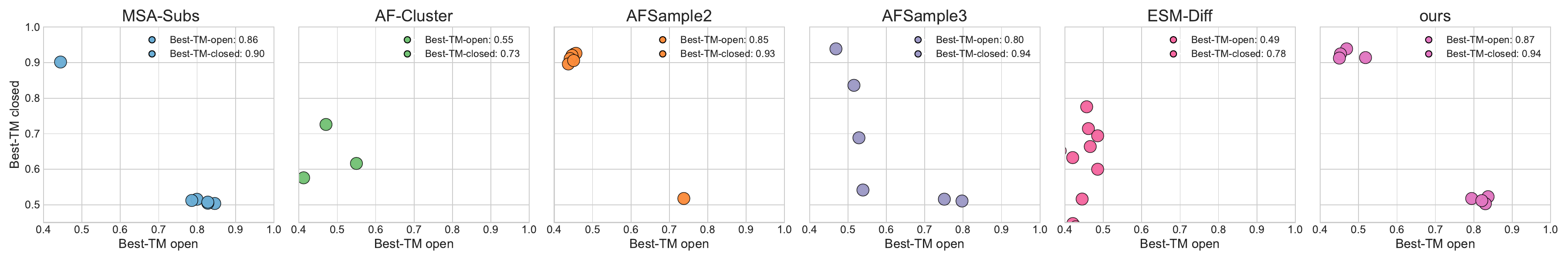}
\end{center}
\caption{Case Study of protein SLC1A1 presented using TM-score axis. Among Folding samples, \method~accurately found conformation hit points. 
}
\label{fig:main_case}
\end{figure*}

\paragraph{LAO (1LAH\_E and 2LAO\_A)}

The Salmonella typhimurium LAO binding protein employs a "venus flytrap" mechanism to capture specific amino acids and deliver them to inner membrane ABC transporters. This precise delivery relies on a dramatic hinge-bending motion that continuously transitions the protein between distinct apo-holo conformational states. In the ligand-free apo state (PDB: 2LAO\_A), the protein domains are widely splayed to expose the binding pocket, whereas substrate entry induces a tight structural collapse into the ligand-bound holo state (PDB: 1LAH\_E) \citep{oh1994structural}. Analyzing these structural extremes not only elucidates the induced-fit dynamics of high-affinity substrate capture, but also explains how this closed conformation functions as a critical trigger for downstream signaling cascades.
% **参考文献：**
% 1. https://www.jbc.org/article/S0021-9258(18)47196-7/pdf

\paragraph{Bacteriophytochrome Photosensory Core Module (4O0P\_A and 4O01\_D) }

The Deinococcus radiodurans bacteriophytochrome photosensory core module acts as a "light-controlled mechanical switch" that translates photon absorption into macroscopic cellular signals via dramatic open-closed conformational shifts. Structural analyses have captured this spatial signal amplification mechanism, starting from a compact, dark-adapted closed resting state (PDB: 4O0P\_A) \citep{takala2014signal}. Upon red-light illumination, a minuscule atomic isomerization of the chromophore cascades into the refolding of an adjacent "tongue" region, culminating in the globally splayed, light-activated open state (PDB: 4O01\_D) \citep{takala2014signal}. Deciphering how this localized photochemical event drives massive long-range structural rearrangements is vital for understanding photoreceptor signaling and designing precise near-infrared optogenetic tools.
% **参考文献：**
% 1. https://www.nature.com/articles/nature13310

\paragraph{MESD (2RQK\_A and 2RQM\_A)}

The Mus musculus mesoderm development protein (MESD) is a specialized endoplasmic reticulum chaperone that utilizes an auto-regulatory fold-switching mechanism to modulate its own activity. NMR studies reveal that in its inactive resting state (PDB: 2RQK\_A), a flexible N-terminal $\alpha$-helix folds back to mask a sticky hydrophobic core, thereby preventing non-specific protein aggregation \citep{kohler2011structure}. To assist in the folding of low-density lipoprotein receptors, this helix undergoes a massive spatial displacement, transforming into an unmasked, active conformation (PDB: 2RQM\_A) that securely binds incompletely folded polypeptides \citep{kohler2011structure}. Analyzing this dramatic secondary structure rearrangement highlights how MESD dynamically exposes its binding interface to maintain protein homeostasis and regulate essential developmental signaling pathways.

% **参考文献：**
% 1. https://www.cell.com/structure/fulltext/S0969-2126(11)00033-5?_returnURL=https%3A%2F%2Flinkinghub.elsevier.com%2Fretrieve%2Fpii%2FS0969212611000335%3Fshowall%3Dtrue

\subsection{IDP}

Intrinsically Disordered Proteins (IDPs) are proteins that lack a stable tertiary structure under physiological conditions \citep{oldfield2014intrinsically, trivedi2022intrinsically}. Unlike globular proteins, IDPs do not fold into a unique three-dimensional conformation. Instead, they exist as ensembles of rapidly inter-converting conformations, which enable them to participate in diverse biological processes such as signaling, regulation, and molecular recognition \citep{holehouse2024molecular}.

Predicting the conformational ensembles of IDPs is crucial for understanding their biological function and interactions. Since IDPs do not adopt a fixed structure, traditional structure prediction approaches that aim for a single static conformation are insufficient. Instead, computational methods focus on generating ensembles of structures that can recapitulate experimentally observable properties such as pariwise distance and radius of gyration \citep{ahmed2020computing}.

\begin{figure*}[t]
\begin{center}
\includegraphics[width=0.99\textwidth]{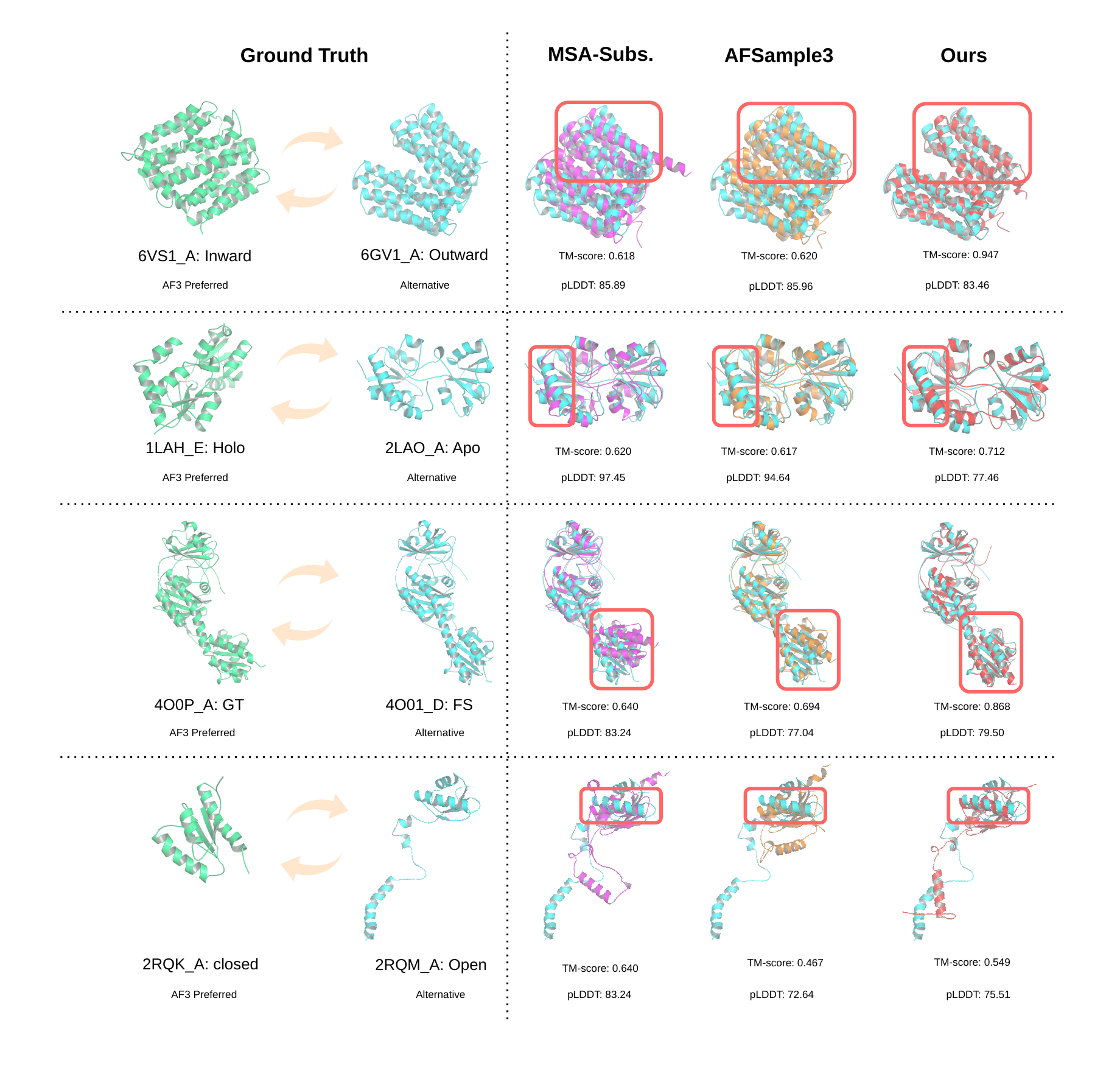}
\end{center}
\caption{Case Study of conformation changing pairs.
}
\label{fig:struct_case}
\end{figure*}

\subsection{BPTI}
The conformational dynamics of bovine pancreatic trypsin inhibitor (BPTI) have been extensively characterized through long-timescale molecular dynamics simulations, where five kinetically distinct conformational clusters have been identified \citep{huber1974structure, brooks1983harmonic}. Owing to this well-established structural landscape, BPTI serves as a representative benchmark for evaluating the capability of models to capture multiple conformational states. Among these clusters, Cluster~3 corresponds to a remote folding mode that is particularly challenging to reproduce and is rarely captured by conventional folding approaches.

\begin{table}
\caption{Protein Conformational Change Dataset: Open-Closed} 
\label{app:dataset_oc23}
\centering
\begin{tabular}{ccccccc}
\toprule

Dataset Type & Conf.1(Open) & Conf.2(Closed) & Length & TM-score & RMSD \\
\midrule

\multirow{45}{*}{Open\_Closed}
& 3FTO\_A & 3DRF\_A & 576 & 0.507 & 4.66 \\
& 4BP8\_A & 4BP9\_A & 714 & 0.523 & 4.31 \\
& 6YED\_A & 6YE0\_A & 343 & 0.565 & 3.79 \\
& 2XE6\_A & 2WZD\_A & 416 & 0.598 & 3.62 \\
& 3TEE\_A & 3VJP\_A & 197 & 0.612 & 2.48 \\
& 3L6G\_A & 3L6H\_A & 253 & 0.617 & 3.34 \\
& 7QGA\_A & 4H2I\_A & 522 & 0.621 & 4.27 \\
& 7CY2\_A & 7CYR\_A & 438 & 0.633 & 2.80 \\
& 3ZSF\_A & 2YLN\_A & 258 & 0.636 & 3.45 \\
& 3IUJ\_A & 3IUQ\_A & 689 & 0.648 & 3.33 \\
& 6HNJ\_A & 6HNI\_A & 316 & 0.656 & 3.01 \\
& 2RQM\_A & 2RQK\_A & 139 & 0.664 & 1.60 \\
& 2KTV\_A & 2KTU\_A & 161 & 0.708 & 3.12 \\
& 6MKA\_A & 6MKJ\_A & 639 & 0.720 & 3.46 \\
& 2WFA\_A & 2WF5\_A & 220 & 0.748 & 2.92 \\
& 3O6W\_A & 3O8M\_A & 484 & 0.749 & 3.14 \\
& 1SI1\_A & 1SI0\_A & 319 & 0.749 & 2.40 \\
& 6HAC\_A & 6HAE\_A & 341 & 0.754 & 2.88 \\
& 6NC7\_A & 6NC6\_A & 474 & 0.755 & 2.79 \\
& 5HO2\_A & 5HO0\_A & 847 & 0.766 & 3.45 \\
& 7C63\_A & 7C66\_A & 415 & 0.781 & 2.04 \\
& 6K8B\_A & 6K85\_B & 290 & 0.824 & 2.18 \\
& 2OLO\_A & 2OLN\_A & 388 & 0.837 & 1.76 \\
& 7CL7\_A & 7CL8\_A & 399 & 0.851 & 1.85 \\
& 2ZPD\_A & 2ZPC\_A & 181 & 0.855 & 1.91 \\
& 4UTO\_A & 4UTP\_A & 308 & 0.857 & 1.61 \\
& 4IRP\_A & 4IRQ\_A & 246 & 0.862 & 1.29 \\
& 2IWV\_A & 2IWW\_A & 279 & 0.884 & 2.18 \\
& 2WIO\_A & 2JJN\_A & 396 & 0.889 & 1.94 \\
& 3QUQ\_A & 3QU2\_A & 243 & 0.895 & 1.27 \\
& 5EQD\_B & 5EQD\_A & 399 & 0.898 & 1.68 \\
& 5K9V\_A & 5K9W\_A & 300 & 0.900 & 0.95 \\
& 6JMX\_A & 6JMY\_A & 253 & 0.908 & 1.67 \\
& 4HJP\_A & 4HJQ\_A & 285 & 0.912 & 1.60 \\
& 3NS8\_A & 2N2K\_A & 75 & 0.922 & 1.26 \\
& 4KLX\_A & 6NNI\_A & 158 & 0.923 & 1.08 \\
& 2FY7\_A & 2FYC\_B & 272 & 0.925 & 1.29 \\
& 6XCS\_A & 6XCQ\_A & 417 & 0.9380 & 1.15 \\
& 7P0N\_A & 7NGE\_A & 388 & 0.946 & 0.33 \\
& 3NC3\_A & 3NC3\_B & 404 & 0.949 & 1.16 \\
& 5AFA\_A & 6TYR\_A & 438 & 0.970 & 0.99 \\
& 3S9B\_A & 3S9A\_A & 235 & 0.986 & 0.44 \\
& 6QSM\_A & 6QSL\_A & 216 & 0.987 & 0.40 \\
& 4PSP\_A & 4NI3\_A & 584 & 0.990 & 0.47 \\
& 3M1Q\_A & 3M1W\_A & 259 & 0.996 & 0.29 \\

\bottomrule
\end{tabular}
    
\end{table}

\begin{table}
\caption{Protein Conformational Change Dataset: Inward-Outward} 
\label{app:dataset_tp16}
\centering
\begin{tabular}{ccccccc}
\toprule

Dataset Type & Conf.1(Inward) & Conf.2(Outward) & Length & TM-score & RMSD \\
\midrule

\multirow{16}{*}{Inward\_Outward}
& 6E9N\_B & 6E9O\_B & 409 & 0.773 & 4.18 \\
& 6GCI\_A & 4C9J\_B & 292 & 0.561 & 4.82 \\
& 6A6N\_A & 7DQV\_A & 587 & 0.788 & 4.30 \\
& 7MJS\_X & 7N98\_A & 458 & 0.756 & 4.54 \\
& 6FHZ\_A & 3VVS\_A & 440 & 0.736 & 4.73 \\
& 6S3Q\_A & 6X3E\_A & 430 & 0.621 & 4.92 \\
& 6XMS\_A & 6XMU\_A & 1091 & 0.759 & 6.21 \\
& 3QF4\_A & 6QV1\_C & 572 & 0.743 & 5.16 \\
& 4Q4A\_B & 6QV1\_B & 584 & 0.730 & 5.42 \\
& 5MKK\_B & 6RAJ\_B & 577 & 0.800 & 4.45 \\
& 6VS1\_A & 6GV1\_A & 387 & 0.775 & 4.20 \\
& 7L17\_A & 4M64\_A & 453 & 0.747 & 4.40 \\
& 6NC7\_A & 6NC9\_A & 469 & 0.675 & 5.60 \\
& 6BVG\_A & 5IWS\_A & 447 & 0.691 & 4.84 \\
& 6BTX\_A & 5AYM\_A & 377 & 0.670 & 5.31 \\
& 5C78\_A & 6HRC\_D & 564 & 0.669 & 4.99 \\

\bottomrule
\end{tabular}
    
\end{table}

\section{Limitations}
\label{limitations}
Like other MSA-based methods, \methods depends on the availability and quality of homologous sequences. It may be less effective for orphan proteins or proteins with shallow MSAs. However, we also recommend to manually have virtual MSA generated and use it as a virtual start-point for \method's MSA editing process, which would partly alleviate lack of evolutionary information.

\begin{table}
\caption{Protein Conformational Change Dataset: Apo-Holo Part. 1} 
\label{app:dataset_apo_holo}
\centering
\begin{tabular}{ccccccc}
\toprule

Dataset Type & Conf.1(Apo) & Conf.2(Holo) & Length & TM-score & RMSD \\
\midrule

\multirow{40}{*}{Apo\_Holo}
& 1AEL\_A & 1URE\_A & 131 & 0.80656 & 2.23 \\
& 1BV2\_A & 1UVB\_A & 91 & 0.82641 & 1.69 \\
& 1C54\_A & 1RGH\_B & 96 & 0.89857 & 1.28 \\
& 1EAL\_A & 1EIO\_A & 127 & 0.83689 & 2.10 \\
& 1F3Y\_A & 1JKN\_A & 165 & 0.82528 & 2.60 \\
& 1FMF\_A & 1ID8\_A & 137 & 0.70031 & 3.11 \\
& 1GH1\_A & 1CZ2\_A & 90 & 0.78371 & 1.98 \\
& 1GQN\_A & 1QFE\_B & 252 & 0.98137 & 1.26 \\
& 1GQZ\_A & 2GKE\_A & 274 & 0.87630 & 2.45 \\
& 1HSI\_B & 1HSH\_D & 99 & 0.94221 & 0.99 \\
& 1I56\_A & 1EL1\_A & 130 & 0.86836 & 1.95 \\
& 1IGP\_A & 2AU6\_A & 175 & 0.97450 & 0.76 \\
& 1JFJ\_A & 1JFK\_A & 134 & 0.53534 & 3.66 \\
& 1K2H\_A & 1ZFS\_B & 93 & 0.52066 & 3.58 \\
& 1LIP\_A & 1JTB\_A & 91 & 0.67509 & 2.88 \\
& 1MUT\_A & 1PUN\_A & 129 & 0.65543 & 3.24 \\
& 1MX7\_A & 1MX8\_A & 134 & 0.91326 & 1.41 \\
& 1NTR\_A & 1KRX\_A & 124 & 0.71050 & 2.96 \\
& 1O1U\_A & 1O1V\_A & 127 & 0.88961 & 2.10 \\
& 1PDB\_A & 1YHO\_A & 186 & 0.93511 & 1.43 \\
& 1TFU\_A & 3UC5\_A & 157 & 0.96727 & 1.06 \\
& 1TJD\_A & 1EEJ\_B & 216 & 0.88661 & 2.08 \\
& 1XSA\_A & 1XSC\_A & 153 & 0.84167 & 2.50 \\
& 1Z15\_A & 1Z17\_A & 344 & 0.69137 & 4.07 \\
& 2CJO\_A & 1ROE\_A & 97 & 0.60864 & 3.31 \\
& 2D9E\_A & 2RS9\_B & 121 & 0.88665 & 1.38 \\
& 2F63\_A & 1EQM\_A & 158 & 0.82701 & 2.28 \\
& 2FHM\_A & 2HLT\_A & 91 & 0.89224 & 1.49 \\
& 2IN2\_A & 2B0F\_A & 182 & 0.90915 & 1.79 \\
& 2JU3\_A & 2JU8\_A & 127 & 0.75585 & 2.73 \\
& 2JWW\_A & 1RTP\_1 & 109 & 0.75840 & 2.46 \\
& 2K43\_A & 2K8R\_A & 133 & 0.74312 & 2.82 \\
& 2L50\_A & 2L51\_B & 102 & 0.77238 & 2.26 \\
& 2L68\_A & 2LKK\_A & 126 & 0.95856 & 0.88 \\
& 2LAO\_A & 1LAH\_E & 238 & 0.71294 & 3.80 \\
& 2LHS\_A & 2BEM\_A & 170 & 0.92676 & 1.42 \\
& 2NLN\_A & 1RRO\_A & 108 & 0.65718 & 3.33 \\
& 2P3M\_A & 2VBT\_A & 136 & 0.87068 & 2.03 \\
& 2UZ5\_A & 2VCD\_A & 137 & 0.78556 & 2.62 \\
& 4AKE\_B & 2ECK\_B & 214 & 0.68870 & 3.76 \\
& 1IJA\_A & 2KID\_A & 148 & 0.80326 & 2.60 \\
& 1JM4\_B & 1WUM\_A & 118 & 0.81256 & 2.35 \\
& 1MO7\_A & 1MO8\_A & 213 & 0.83160 & 2.87 \\
& 1SKT\_A & 1TNQ\_A & 90 & 0.57484 & 3.12 \\
& 1SYM\_B & 1XYD\_B & 92 & 0.58116 & 3.41 \\
& 1W4U\_A & 1UR6\_A & 147 & 0.76067 & 2.86 \\
& 2KXL\_A & 2K0G\_A & 142 & 0.72183 & 3.08 \\
& 2LKC\_A & 2LKD\_A & 178 & 0.80667 & 2.81 \\
& 1LMZ\_A & 1P7M\_A & 187 & 0.86741 & 2.34 \\
& 2CG7\_A & 2CG6\_A & 90 & 0.58395 & 2.31 \\

\bottomrule
\end{tabular}
    
\end{table}

\begin{table}
\caption{Protein Conformational Change Dataset: Apo-Holo Part. 2} 
\label{app:dataset_apo_holo_2}
\centering
\begin{tabular}{ccccccc}
\toprule

Dataset Type & Conf.1(Apo) & Conf.2(Holo) & Length & TM-score & RMSD \\
\midrule

\multirow{40}{*}{Apo\_Holo}
& 1URP\_D & 2DRI\_A & 271 & 0.76218 & 3.36 \\
& 1ORM\_A & 1QJ8\_A & 148 & 0.56591 & 4.55 \\
& 1PFL\_A & 1FIL\_A & 139 & 0.89035 & 1.65 \\
& 1FSF\_A & 1FQO\_B & 266 & 0.96975 & 1.11 \\
& 1AKZ\_A & 1SSP\_E & 223 & 0.94441 & 1.50 \\
& 2AI6\_A & 2OZW\_A & 125 & 0.93468 & 1.45 \\
& 1VR6\_A & 1RZM\_A & 338 & 0.79766 & 2.05 \\
& 1Y3Q\_A & 1Y3N\_A & 490 & 0.77853 & 4.22 \\
& 1GUD\_A & 1RPJ\_A & 288 & 0.76355 & 3.65 \\
& 1EX6\_B & 1EX7\_A & 186 & 0.78325 & 3.15 \\
& 1WD7\_B & 1WCW\_A & 254 & 0.73038 & 3.66 \\
& 1W0J\_E & 1E1R\_F & 466 & 0.82826 & 3.59 \\
& 1RF5\_A & 1RF4\_A & 427 & 0.84492 & 2.99 \\
& 1S2O\_A & 1TJ5\_A & 244 & 0.81531 & 3.28 \\
& 1K5H\_A & 1Q0Q\_A & 398 & 0.86540 & 3.10 \\
& 1ZOL\_A & 1O03\_A & 221 & 0.83766 & 2.72 \\
& 1VIY\_C & 1VHL\_A & 208 & 0.89732 & 2.15 \\
& 1ZA1\_A & 1Q95\_A & 310 & 0.94372 & 1.63 \\
& 1JEJ\_A & 1JG6\_A & 351 & 0.92519 & 2.10 \\
& 1HOO\_B & 1CG0\_A & 431 & 0.94270 & 2.21 \\
& 1E5L\_A & 1E5Q\_A & 449 & 0.91684 & 2.44 \\
& 1HW1\_B & 1H9G\_A & 223 & 0.91871 & 1.67 \\
& 1L0W\_B & 1G51\_A & 580 & 0.96544 & 1.77 \\
& 1OTJ\_D & 1GY9\_A & 279 & 0.94633 & 1.74 \\
& 1EVK\_A & 1EVL\_A & 401 & 0.95845 & 1.64 \\
& 1G6W\_D & 1K0B\_C & 255 & 0.94716 & 1.36 \\
& 1NJG\_B & 1NJF\_A & 239 & 0.95377 & 1.33 \\
& 1RKA\_A & 1GQT\_A & 305 & 0.97034 & 1.22 \\
& 1K6W\_A & 1K70\_A & 423 & 0.98376 & 1.08 \\
& 1YL5\_B & 1YL7\_A & 245 & 0.95051 & 1.23 \\
& 6OY9\_B & 1A0R\_B & 339 & 0.94683 & 1.75 \\
& 1A6D\_A & 1A6E\_A & 503 & 0.99177 & 0.83 \\
& 2RCS\_H & 1AJ7\_H & 216 & 0.57441 & 3.36 \\
& 1AW2\_A & 1AW1\_B & 254 & 0.97952 & 1.02 \\
& 1RKM\_A & 1B6H\_A & 517 & 0.88495 & 3.03 \\
& 7AZP\_A & 4PJ1\_A & 524 & 0.63845 & 4.85 \\
& 4LP5\_A & 4P2Y\_A & 301 & 0.75727 & 3.52 \\
& 1CFC\_A & 5DOW\_A & 146 & 0.41114 & 4.79 \\
& 2KQ2\_A & 2KW4\_A & 147 & 0.33954 & 5.43 \\
& 1DMO\_A & 3CLN\_A & 148 & 0.31685 & 4.50 \\
\bottomrule
\end{tabular}
    
\end{table}

\begin{table}
\caption{Protein Conformational Change Dataset: Fold-Switch Part. 1} 
\label{app:dataset_fold_switch_1}
\centering
\begin{tabular}{ccccccc}
\toprule

Dataset Type & Conf.1 & Conf.2 & Length & TM-score & RMSD \\
\midrule

\multirow{38}{*}{Fold\_Switch}
& 1K0N\_A & 1RK4\_B & 241 & 0.73532 & 2.58 \\
& 1MNM\_C & 1MNM\_D & 87 & 0.75257 & 2.07 \\
& 1NQJ\_B & 1NQD\_A & 119 & 0.86162 & 0.91 \\
& 1NOC\_A & 1QOM\_B & 388 & 0.87930 & 2.64 \\
& 1QS8\_B & 1MIQ\_B & 329 & 0.87043 & 2.64 \\
& 1REP\_C & 2Z9O\_B & 251 & 0.59390 & 4.49 \\
& 1UXM\_K & 2NAM\_A & 153 & 0.18512 & 5.02 \\
& 1X0G\_A & 1X0G\_D & 112 & 0.55323 & 2.36 \\
& 1XJU\_B & 1XJT\_A & 163 & 0.76203 & 2.32 \\
& 1XNT\_A & 3LQC\_A & 183 & 0.72217 & 2.90 \\
& 2HDM\_A & 2N54\_B & 92 & 0.30988 & 3.57 \\
& 2OUG\_C & 6C6S\_D & 162 & 0.59234 & 2.88 \\
& 3HDF\_A & 3HDE\_A & 140 & 0.77421 & 2.92 \\
& 3IFA\_A & 5ET5\_A & 338 & 0.83972 & 1.27 \\
& 3J7W\_B & 3J7V\_G & 345 & 0.65009 & 3.80 \\
& 3JV6\_A & 1ZK9\_A & 101 & 0.53404 & 2.32 \\
& 3KUY\_A & 5C3I\_F & 135 & 0.73420 & 1.80 \\
& 3M1B\_F & 3LOW\_A & 99 & 0.54691 & 1.70 \\
& 3O44\_A & 1XEZ\_A & 593 & 0.60135 & 3.55 \\
& 3QY2\_A & 1QB3\_A & 117 & 0.78319 & 0.75 \\
& 3TP2\_A & 5LJ3\_M & 229 & 0.81802 & 2.37 \\
& 3UYI\_A & 3V0T\_A & 337 & 0.85166 & 1.48 \\
& 3ZWG\_N & 4TSY\_D & 179 & 0.84118 & 0.83 \\
& 4AAN\_A & 4AAL\_A & 341 & 0.87190 & 2.58 \\
& 4GQC\_C & 4GQC\_B & 164 & 0.91414 & 1.35 \\
& 4J3O\_F & 2JMR\_A & 154 & 0.80276 & 1.96 \\
& 5HK5\_H & 4JPH\_B & 147 & 0.68506 & 2.45 \\
& 4NC9\_C & 4N9W\_A & 390 & 0.82927 & 2.77 \\
& 4O0P\_A & 4O01\_D & 523 & 0.84290 & 3.50 \\
& 4PHQ\_A & 2WCD\_X & 298 & 0.50032 & 4.64 \\
& 4PYI\_A & 4PYJ\_A & 221 & 0.88175 & 1.24 \\
& 4QHF\_A & 4QHH\_A & 110 & 0.64018 & 2.15 \\
& 4RWN\_A & 4RWQ\_B & 357 & 0.88668 & 2.56 \\
& 4UV2\_D & 4Q79\_F & 262 & 0.63563 & 2.59 \\
& 4Y0M\_J & 4XWS\_D & 227 & 0.88000 & 1.34 \\
& 4ZRB\_C & 4ZRB\_H & 137 & 0.92908 & 0.91 \\
& 5LY6\_B & 5AOE\_B & 471 & 0.47849 & 4.27 \\

\bottomrule
\end{tabular}
    
\end{table}

\begin{table}
\caption{Protein Conformational Change Dataset: Fold-Switch Part. 2} 
\label{app:dataset_fold_switch_2}
\centering
\begin{tabular}{ccccccc}
\toprule

Dataset Type & Conf.1 & Conf.2 & Length & TM-score & RMSD \\
\midrule

\multirow{38}{*}{Fold\_Switch}
& 5C1V\_A & 5C1V\_B & 346 & 0.92330 & 1.04 \\
& 5FLU\_E & 2UY7\_D & 163 & 0.69028 & 3.41 \\
& 5HMG\_A & 3ZTJ\_E & 328 & 0.96356 & 0.54 \\
& 5I2M\_A & 5I2S\_A & 422 & 0.37327 & 4.47 \\
& 5JZH\_A & 5JZT\_G & 424 & 0.57162 & 3.44 \\
& 5KEQ\_F & 1DZL\_A & 483 & 0.89529 & 2.04 \\
& 5L35\_D & 5L35\_G & 422 & 0.89498 & 2.88 \\
& 3R9J\_C & 2KXO\_A & 77 & 0.41989 & 2.69 \\
& 1CEE\_B & 2K42\_A & 59 & 0.28474 & 3.72 \\
& 2H44\_A & 1RKP\_A & 326 & 0.88525 & 1.39 \\
& 2GRM\_B & 2AXZ\_A & 317 & 0.90578 & 1.21 \\
& 2C1V\_B & 2C1U\_C & 338 & 0.85690 & 2.49 \\
& 3KDS\_G & 2CE7\_C & 465 & 0.54137 & 3.17 \\
& 2GED\_B & 1NRJ\_B & 193 & 0.60810 & 2.18 \\
& 2LEL\_A & 2K0Q\_A & 74 & 0.54195 & 2.49 \\
& 2LV1\_A & 6LNI\_A & 147 & 0.13674 & 3.41 \\
& 2KKW\_A & 2N0A\_D & 140 & 0.18927 & 5.31 \\
& 1IYT\_A & 2NAO\_F & 42 & 0.22988 & 4.45 \\
& 2MWF\_A & 2NNT\_A & 32 & 0.20292 & 3.33 \\
& 1JFK\_A & 2NXQ\_B & 134 & 0.26832 & 4.16 \\
& 2P3V\_D & 2P3V\_A & 256 & 0.95562 & 1.18 \\
& 5JYT\_A & 2QKE\_E & 106 & 0.44649 & 3.53 \\
& 3G0H\_A & 3EWS\_B & 424 & 0.62219 & 5.10 \\
& 2VFX\_L & 3GMH\_L & 206 & 0.64991 & 2.40 \\
& 3J9C\_A & 4H2A\_A & 562 & 0.73689 & 2.99 \\
& 3NJQ\_A & 2PBK\_B & 193 & 0.84874 & 2.11 \\
& 3T1P\_A & 1KCT\_A & 371 & 0.81432 & 2.12 \\
& 4OW6\_B & 4AE0\_A & 535 & 0.64985 & 2.56 \\
& 4B3O\_B & 3MEE\_A & 441 & 0.45449 & 4.94 \\
& 4DXT\_A & 4DXR\_A & 198 & 0.91972 & 1.38 \\
& 4G0D\_Z & 4FU4\_C & 26 & 0.30892 & 1.98 \\
& 2LEP\_A & 4HDD\_A & 69 & 0.39627 & 1.46 \\
& 4RMB\_B & 4RMB\_A & 166 & 0.87174 & 1.12 \\
& 4YDQ\_B & 4TWA\_A & 497 & 0.94136 & 2.07 \\
& 5BMY\_A & 5B3Z\_A & 389 & 0.94130 & 2.05 \\
& 5EC5\_P & 3ZXG\_B & 298 & 0.57958 & 3.25 \\
& 5F5R\_B & 5F3K\_A & 238 & 0.72250 & 2.23 \\
& 5FHC\_J & 1EBO\_E & 98 & 0.24518 & 5.03 \\
& 7AHL\_E & 4YHD\_G & 293 & 0.79245 & 1.70 \\
& 6Z4U\_A & 7KDT\_B & 97 & 0.17355 & 3.72 \\

\bottomrule
\end{tabular}
    
\end{table}

\section{Additional Methodological Details and Evaluation}
\label{app:additional_evaluation}

\subsection{Initial MSAs and Structure Generation}
\methods starts from the complete searched MSA available for each target, without preprocessing it using another MSA-editing method. For the inward--outward transporter dataset (TP16) and the open--closed dataset (OC23), we use publicly released MSAs from the AFSample2 and AFSample3 studies. For the Apo--Holo and Fold--Switch datasets, initial MSAs are generated using the standard Protenix-Server\citep{bytedance2025protenix} MSA-search pipeline.

Starting from this initial alignment, \methods explores a tree of MSA states by selecting an existing node and applying further editing operations. Every edited MSA generated within the folding budget is submitted to Protenix, the structure prediction module used in our experiments, and retained in the search trajectory. Its structural outcome is therefore observed through folding before it can inform subsequent exploration.

The anchor-structure set serves a separate purpose: maintaining a memory of structurally diverse predictions. Admission to this set depends on an RMSD threshold relative to existing anchors. This criterion governs anchor-set updates; it does not determine whether an edited MSA is folded or retained in the search trajectory.

\subsection{Search-Time Information and Reference-Based Evaluation}
\methods requires neither advance knowledge of whether a target exhibits multiple conformations nor a specified number of conformational states. Experimentally determined reference conformations are not supplied to the search. Instead, MSA editing is guided by the predicted structures and the resulting search history. The same procedure can therefore be applied to proteins without previously characterized alternative conformations.

Proteins with experimentally characterized conformations provide reference structures for evaluating conformational coverage. Given all predictions $\mathcal{Y}_i$ generated for target $i$ within the folding budget, the best-matching TM-score for reference conformation $r_{i,c}$ is
\begin{equation}
T_{i,c}=\max_{y\in\mathcal{Y}_i}\operatorname{TM}(y,r_{i,c}).
\end{equation}
Preferred and alternative reference states are evaluated separately, following the same protocol for all methods. These scores assess whether a method samples each reference state within its budget. They do not require selecting two MSAs during search, assume that only two states exist, or solve the separate problem of identifying biologically relevant alternatives without experimental references.

\subsection{Confidence Analysis on Intrinsically Disordered Proteins}
We examine whether the IDP results can be attributed to generating unusually low-confidence structures. We compare the average pLDDT of structures generated by \method, AFSample3, and MSA-Subsampling. We additionally pool generated samples across these methods and calculate Pearson and Spearman correlations between pLDDT and the downstream IDP error metrics: pairwise-distance (PWD) MAE, radius-of-gyration ($R_g$) MAE, and contact-map MAE.

\begin{table}[htbp]
\centering
\caption{Mean prediction confidence on the IDP benchmark.}
\label{tab:additional_idp_confidence}
\begin{tabular}{lc}
\toprule
Method & Mean pLDDT \\
\midrule
\method & 78.21 \\
AFSample3 & 77.31 \\
MSA-Subsampling & 78.61 \\
\bottomrule
\end{tabular}
\end{table}

\begin{table}[htbp]
\centering
\caption{Association between pLDDT and IDP evaluation errors across pooled samples. Lower MAE indicates better agreement with the reference ensemble.}
\label{tab:additional_idp_correlations}
\begin{tabular}{lrr}
\toprule
Metric & Pearson $r$ & Spearman $\rho$ \\
\midrule
PWD MAE & $-0.550$ & $-0.643$ \\
$R_g$ MAE & $-0.431$ & $-0.462$ \\
Contact MAE & $-0.140$ & $-0.162$ \\
\bottomrule
\end{tabular}
\end{table}

The three methods have similar mean pLDDT values. All reported correlations are negative, with the strongest association for PWD MAE and the weakest for contact-map MAE. Thus, lower confidence is not associated with better IDP metrics in this analysis. These observations argue against an explanation based solely on producing low-confidence structures, although they do not establish a causal relationship between confidence and ensemble accuracy. 

\subsection{Performance on Additional Classification Task}
\paragraph{Setting.}
We construct a binary classification benchmark combining TP16 as the positive set with the larger CAMEO-test used in \citep{gong2025steering} as the negative set. The task evaluates identification of known multi-conformational proteins against this background.

\paragraph{Generation and scoring.}
We compare \method, MSA-Subsampling\citep{del2021sampling}, and AFSample3\citep{kalakoti2026afsample3}. Each method starts from the full MSA and generates up to 20 candidate structures per target. For TP16, the preferred reference $r_i$ is the experimentally characterized state corresponding to the target's starting conformation. For CAMEO-test, $r_i$ is the available experimental structure. These references are used for evaluation.

To reduce artifacts from severely distorted predictions, we retain a CAMEO-test candidate only when its TM-score to $r_i$ is at least $0.7$. Denoting the resulting candidate set by $\widetilde{\mathcal{Y}}_i$, we exclude targets with an empty set and calculate
\begin{equation}
s_i=\min_{y\in\widetilde{\mathcal{Y}}_i}\operatorname{TM}(y,r_i).
\end{equation}
This target-level score corresponds to \texttt{min\_tm\_to\_preferred\_structure}. Lower values indicate that the retained ensemble contains a prediction farther from the preferred reference. Filtering is performed only during evaluation and leaves the generated predictions unchanged.

\paragraph{Metrics and results.}
We report AUPRC, computed by treating TP16 as the positive class and ranking targets by increasing $s_i$ (equivalently, using $-s_i$ as the positive-class score). We also report the absolute difference between the mean scores of retained CAMEO-test and TP16 targets, $\Delta_{\mathrm{mean}}=|\overline{s}_{\mathrm{CAMEO}}-\overline{s}_{\mathrm{TP16}}|$. Larger values indicate better ranking performance and greater mean separation, respectively.

\begin{table}[htbp]
\centering
\caption{Classification results under the stated CAMEO-test filtering protocol, using up to 20 candidate structures per target. Best values are bolded.}
\label{tab:additional_classification}
\begin{tabular}{lcc}
\toprule
Method & AUPRC $\uparrow$ & $\Delta_{\mathrm{mean}}$ $\uparrow$ \\
\midrule
\method & \textbf{0.740} & \textbf{0.193} \\
MSA-Subsampling & 0.525 & 0.031 \\
AFSample3 & 0.669 & 0.064 \\
\bottomrule
\end{tabular}
\end{table}

\methods achieves the highest AUPRC and the largest mean separation under this protocol. These results support the utility of its generated structural ensembles for prioritizing known multi-conformational targets in this mixed benchmark.

% \clearpage
% \newpage
% \input{checklist.tex}

\end{document}